\documentclass[10pt,twocolumn,letterpaper]{article}

\usepackage{preprint}

\usepackage{cuted} %< for strip environment

\usepackage{currfile} %< for \currfilebase macro

\usepackage{colortbl}
\usepackage{pifont}
\usepackage{placeins} % Keep experiment floats before the conclusion
\usepackage{listings} % Shaded prompt and payload boxes in supplementary material
\usepackage{caption} %< for "\captionof" commands (teaser)
\definecolor{accentblue}{rgb}{0.21,0.49,0.74}
\usepackage[breaklinks,colorlinks,allcolors=accentblue]{hyperref}

\title{DrillMem: Progressive Retrieval over Hierarchical Memory for Long-Horizon Robotic Manipulation}

\author{%
Haoyue Zhang$^{1,*}$, Xuanzhi Feng$^{1,*}$, Hanyong Wang$^{1}$, Ruolan Jiao$^{1}$, Weiheng Gao$^{1}$,\\
Yongjiang Liu$^{1}$, Xiaoyi Pang$^{1}$, Jingcai Guo$^{2}$, Jie Zhang$^{1,\dagger}$, Song Guo$^{1}$\\[6pt]
{\normalsize $^{1}$The Hong Kong University of Science and Technology \qquad $^{2}$The Hong Kong Polytechnic University}\\[2pt]
{\small $^{*}$Equal contribution \qquad $^{\dagger}$Corresponding author}%
}

\begin{document}
\maketitle
% =========================================================================
% Abstract (arXiv Preprint Version)
% =========================================================================

\begin{abstract}
Long-horizon robotic manipulation often depends on past events that are no longer observable, yet the evidence required to resolve them varies across decisions.
Existing memory approaches either compress or preselect interaction history (\ie, keyframes), potentially discarding details needed later, or repeatedly invoke a costly vision-language model (VLM) planner to search past observations.
We propose \textbf{DrillMem}, a framework for decision model-based progressive retrieval that decouples memory inspection from high-level planning.
DrillMem retains interaction history in an event-aligned hierarchy, comprising event summaries (L1), object and action records with keyframes (L2), and full event videos (L3).
Guided by unresolved information needs tracked in working memory, a lightweight Memory Driller locates relevant events and progressively retrieves finer-grained evidence only when necessary, stopping when the evidence is judged sufficient for the next decision or the retrieval budget is exhausted.
The resulting compact evidence packet is provided to the VLM planner in a single planning call to direct a frozen vision-language-action (VLA) policy.
Across five-seed evaluations on RoboMemArena, DrillMem achieves the highest task and cumulative success rates—improving task success by 5.4--11.6 percentage points over full-context and direct search-tool baselines—while cutting total planning latency by 41.2\%--59.6\% and 21.7\%--64.5\%, respectively.
These results show the benefits of matching memory granularity to decision needs while reducing costly planner calls.
\end{abstract}

% =========================================================================
% Section 1: Introduction (arXiv Preprint Version)
% =========================================================================

\section{Introduction}
\label{sec:intro}

\begin{figure*}[t]
  \centering
  \includegraphics[width=\linewidth]{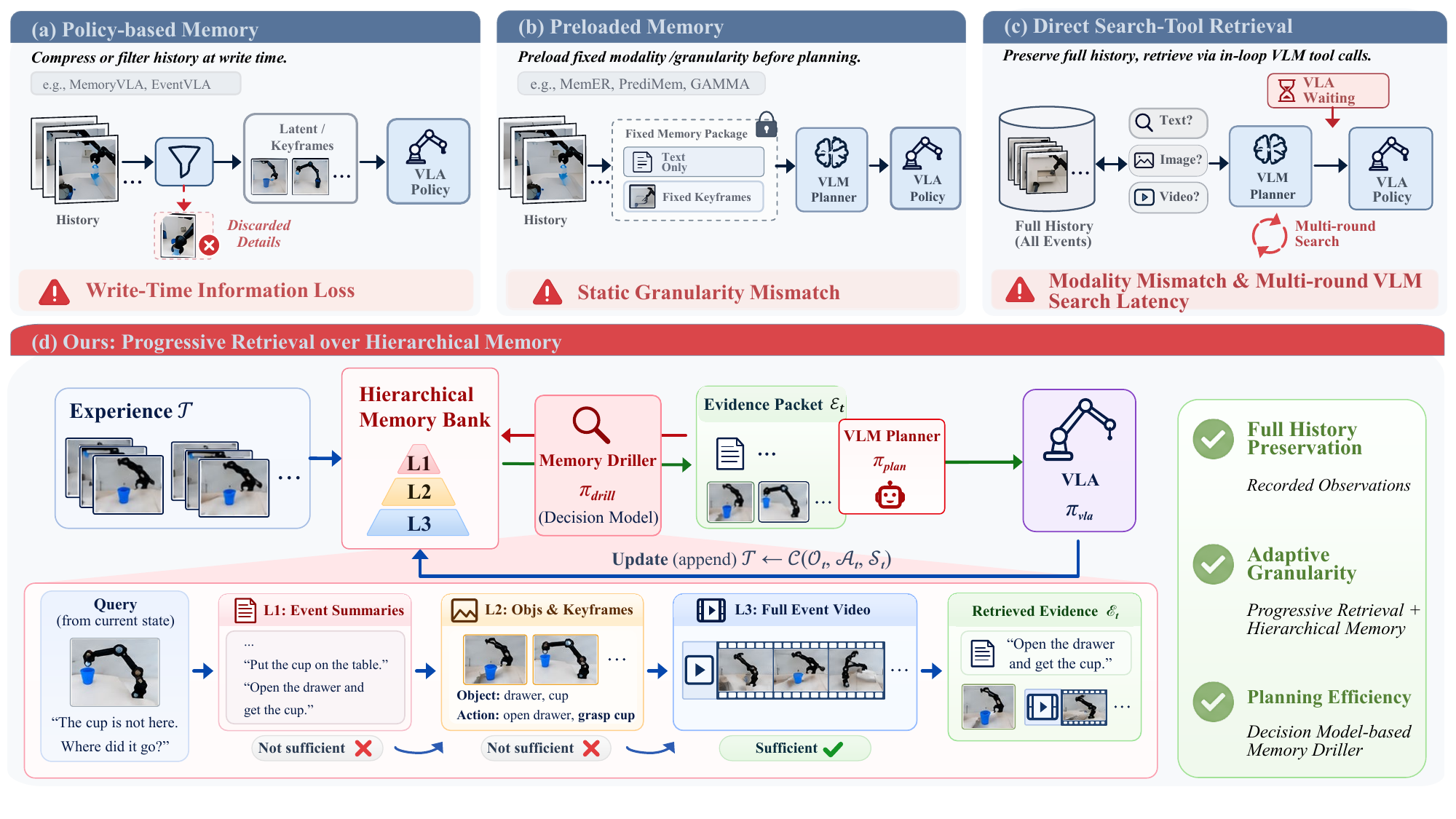}
  \caption{\textbf{Comparison of memory paradigms for long-horizon robotic manipulation.}
  \textbf{(a) Policy-based Memory} compresses or filters history at write time, risking \textit{write-time information loss} of discarded details.
  \textbf{(b) Preloaded Memory} preloads a fixed memory package (text-only or fixed keyframes) before planning, risking \textit{static granularity mismatch}.
  \textbf{(c) Direct Search-Tool Retrieval} preserves full history but queries it via in-loop VLM tool calls, incurring \textit{modality mismatch and multi-round VLM search latency} that delays low-level VLA execution.
  \textbf{(d) Ours (DrillMem)} organizes full history into a three-level hierarchical memory bank (L1--L3) and employs a lightweight Memory Driller to perform coarse-to-fine progressive retrieval. The resulting compact evidence packet is injected into the VLM planner to issue action instructions for VLA while retaining the recorded history and keeping intermediate retrieval outside the primary planner.}
  \label{fig:teaser}
\end{figure*}

Recent advances in Vision-Language-Action (VLA) models and robot foundation policies~\cite{rt1, rt2, openvla, pi0, octo, roboflamingo} have enabled increasingly capable robotic manipulation. However, executing long-horizon tasks remains challenging when the information required for decision-making is no longer visible in the current observation.
Objects may be moved into closed receptacles, previously inspected regions may become occluded, and earlier manipulation attempts may have uncertain outcomes. For example, a robot instructed to pour liquid twice before relocating a bottle must remember not only the intended actions but also whether both pours were actually completed (\cref{fig:teaser}d). Such tasks require access to historical evidence about milestones, object states, and physical interactions. Crucially, different decisions require different forms and granularities of historical evidence.

Two common memory designs for manipulation agents are \textit{policy-based memory} (\cref{fig:teaser}a) or \textit{preloaded memory} (\cref{fig:teaser}b). Both \textbf{discard or re-organize history before use}.
Policy-based methods~\cite{memoryvla2026, eventvla2026, lamemvla2026, memorywam2026, mem2026} encode observations as fixed-capacity latent tokens or select sparse keyframes at write time to guide low-level execution. The resulting \textbf{write-time information loss} (\cref{fig:teaser}a) can remove visual details needed to verify past events in future subtasks.
Preloaded memory frameworks~\cite{memer2026, predimem2026, gamma2026} supply a high-level vision-language model (VLM) planner with selected text summaries or keyframes. Restricting the available evidence to these representations can create a \textbf{static granularity mismatch} (\cref{fig:teaser}b). Text can omit pixel-level geometry, keyframes can miss continuous transitions (\eg, slippage during placement or occluded contacts), and appending uncompressed video overloads the context and introduces visual interference. This motivates \textit{preserving the full history and retrieving relevant evidence on demand}.

Full history enables on-demand retrieval. Drawing on tool-use and memory-management patterns~\cite{toolformer, memgpt}, \textit{direct search-tool retrieval} lets the primary VLM planner query the full episodic archive through multiple tool calls (\cref{fig:teaser}c), creating two bottlenecks in closed-loop manipulation.
\begin{enumerate}
    \item \textbf{Modality and Granularity Mismatch.} Task milestones can be checked through summaries, object and layouts through keyframes, and dynamic interactions through video. Unstructured search can return insufficient text or redundant video instead of evidence in the required modality and granularity on the first query (\cref{fig:teaser}c).
    \item \textbf{Multi-round Search Latency and Execution Delays.} Closed-loop control requires real-time responses, but encoding multi-view streams is already costly. Repeated queries increase token usage and can add seconds of planning latency, delaying low-level VLA execution (\cref{fig:teaser}c) and degrading overall system throughput.
\end{enumerate}

We propose \textbf{DrillMem} (\cref{fig:teaser}d) to preserve the full observation history, retrieve evidence at the required granularity, and reduce planning overhead. DrillMem couples an online hierarchical memory bank with progressive memory retrieval controlled by a lightweight Memory Driller.
DrillMem causally segments trajectories into events and stores three aligned views: event summaries (L1) for lightweight semantic indexing, object and action records with keyframes (L2) for spatial and entity verification, and full event videos (L3) for resolving fine-grained physical dynamics.
The Memory Driller handles retrieval on behalf of the primary planner, using unresolved questions in working memory to guide retrieval from L1 to L3. In the missing-cup example (\cref{fig:teaser}d), it checks L1 summaries, retrieves L2 keyframes if text is insufficient, and inspects L3 video segments if contact dynamics remain unresolved, stopping when the sufficiency gate is satisfied or retrieval limits are reached.
The VLM planner receives the compact evidence packet, recent memory, and working memory in a single pass, then issues subtask instructions to the frozen VLA policy for closed-loop execution.

In summary, the main contributions of this paper are as follows:
\begin{itemize}
    \item \textbf{Decoupled Progressive Memory Framework.} DrillMem preserves the full observation history while reducing retrieval and planning overhead. It separates coarse-to-fine retrieval by a lightweight Memory Driller from single-pass subtask planning by the VLM planner, directing a frozen VLA policy.
    \item \textbf{Hierarchical Memory Bank and Adaptive Retrieval.} An online hierarchical memory bank organizes trajectories into event summaries (L1), object and action records with keyframes (L2), and full event videos (L3). Progressive retrieval queries these levels adaptively based on working memory and stops at the first level judged sufficient or at the retrieval limit, limiting context growth.
    \item \textbf{Empirical Validation and Diagnostic Analysis.} Across five-seed evaluations on RoboMemArena, RoboMME, and LIBERO-Pro-Long, DrillMem improves task success by 5.4--11.6 percentage points over controlled baselines on long-horizon RoboMemArena, achieves the highest overall accuracy under a compact 4B planner on RoboMME, and maintains baseline accuracy without regression on shorter-horizon LIBERO-Pro-Long, while reducing total planning latency on RoboMemArena by 41.2\%--59.6\% relative to Full Context and 21.7\%--64.5\% relative to Direct Search-Tool Retrieval.
\end{itemize}

% =========================================================================
% Section 2: Related Work / 第 2 章：相关工作
% =========================================================================

\section{Related Work}
\label{sec:related_work}

% -------------------------------------------------------------------------
% 2.1 Policy-Based Memory in VLA Models / 2.1 视觉-语言-动作模型中的策略内记忆 (单段)
% -------------------------------------------------------------------------
\subsection{Policy-Based Memory in VLA Models}
\label{sec:related_policy_memory}

% To overcome the Markovian limitations of single-frame Vision-Language-Action (VLA) models and robotic foundation policies~\cite{rt1, rt2, openvla, pi0, octo, roboflamingo} under partial observability, recent efforts integrate historical temporal representations directly into low-level policy networks. 
% One prevailing direction compresses historical observations into latent representations, such as merging perceptual and cognitive memory tokens~\cite{memoryvla2026}, learning persistent latent memory tokens~\cite{lamemvla2026, memorywam2026}. 
% Another direction filters visual inputs at write time by predicting predictive keyframes~\cite{eventvla2026}, blending short-term video clips with long-term linguistic summaries~\cite{mem2026}, or associating historical visual anchors with stage counters~\cite{seekhide2026}. 
% While these approaches enhance short-to-medium temporal continuity, they fundamentally suffer from \textbf{write-time information loss} (\cref{fig:teaser}a): filtering occurs before future subtasks are known, permanently discarding fine-grained visual details (\eg, object orientations in closed receptacles or subtle slip dynamics during release) with no mechanism for explicit retrospective verification. 
% In contrast, \textbf{DrillMem} avoids lossy write-time policy compression and preserves frozen \textbf{VLA Policy} ($\pi_{\text{vla}}$) weights, archiving complete interactions in an external \textbf{Hierarchical Memory Bank} ($\mathcal{M}_t^{\text{bank}}$) to achieve zero information loss.

Under partial observability, a single frame may not contain enough information to serve as a Markov state for Vision-Language-Action (VLA) models and robotic foundation policies~\cite{rt1, rt2, openvla, pi0, octo, roboflamingo}. Recent methods address this by embedding history in low-level policies. One line compresses observations into latent representations by merging perceptual and cognitive memory tokens~\cite{memoryvla2026}, constructing latent memory tokens~\cite{lamemvla2026}, or combining recent frames with compressed long-range memory~\cite{memorywam2026}. Another filters visual history at write time by predicting keyframes~\cite{eventvla2026}, combining short-term clips with long-term language summaries~\cite{mem2026}, or linking visual anchors to stage counters~\cite{seekhide2026}. Compressed or selectively retained history supports temporal continuity but can incur \textbf{write-time information loss} (\cref{fig:teaser}a), omitting details later needed for retrospective verification (\eg, object orientations in closed receptacles or subtle slippage during release). DrillMem keeps the VLA policy frozen and archives complete interaction records in an external hierarchical memory bank, avoiding information loss from write-time policy compression.
% -------------------------------------------------------------------------
% 2.2 Preloaded Memory in VLM+VLA Dual Systems / 2.2 VLM+VLA 双系统中的预加载记忆 (单段)
% -------------------------------------------------------------------------
\subsection{Preloaded Memory in VLM+VLA Dual Systems}
\label{sec:related_preloaded_memory}

Hierarchical dual-system architectures~\cite{saycan, innermonologue, voxposer, copa, ji2025robobrain, hime2026, harnessvla2026} separate high-level language or vision-language reasoning from low-level robotic execution. Memory mechanisms include learned keyframe selection~\cite{memer2026, predimem2026}, text-based banks~\cite{gamma2026}, structured concept or procedural states~\cite{accm2026, pam2026}, and memory built through proactive exploration~\cite{proactivevla2026}. When planning uses a fixed evidence modality, one-shot packaging can exhibit \textit{static granularity mismatch} (\cref{fig:teaser}b): text-only summaries discard visual geometry, static keyframes miss continuous physical transitions (\eg, slippage during placement or occluded contacts), and appending raw video streams increases context load. DrillMem addresses this trade-off by structuring episodic history into synchronized event summaries (L1), object and action records with keyframes (L2), and full event videos (L3), adaptively retrieving the necessary evidence granularity before the VLM planner issues subtask instructions to the VLA policy.
% -------------------------------------------------------------------------
% 2.3 Multimodal and Tool-Based Memory Retrieval / 2.3 多模态与基于工具的记忆检索 (单段)
% -------------------------------------------------------------------------
\subsection{Multimodal and Tool-Based Memory Retrieval}
\label{sec:related_tool_retrieval}

Tool use and on-demand memory access have been explored in VLM agents, long-video understanding, personalized dialogue, and embodied agents~\cite{toolformer, memgpt, eventmemagent2026, nie2026personavlm}. Related approaches maintain task-driving states for GUI agents~\cite{atmem2026} or organize compressed and hierarchical multimodal memories~\cite{moviechat, mmmem2026, embodiedrag2024}.
In closed-loop robot manipulation, direct search-tool retrieval has two bottlenecks (\cref{fig:teaser}c). Unconstrained queries struggle to match the required modality and granularity in one step, while repeated tool calls by VLM planner increase latency and token use, delaying downstream robotic execution.
DrillMem delegates multi-step retrieval to a lightweight Memory Driller, passing a compact evidence packet to the VLM planner in a single pass. This retains the recorded visual history while keeping intermediate retrieval outside the primary planner.
% =========================================================================
% Section 3: Method (arXiv Preprint Version)
% =========================================================================

\section{Method}
\label{sec:method}

\begin{figure*}[t]
  \centering
  \includegraphics[width=\linewidth]{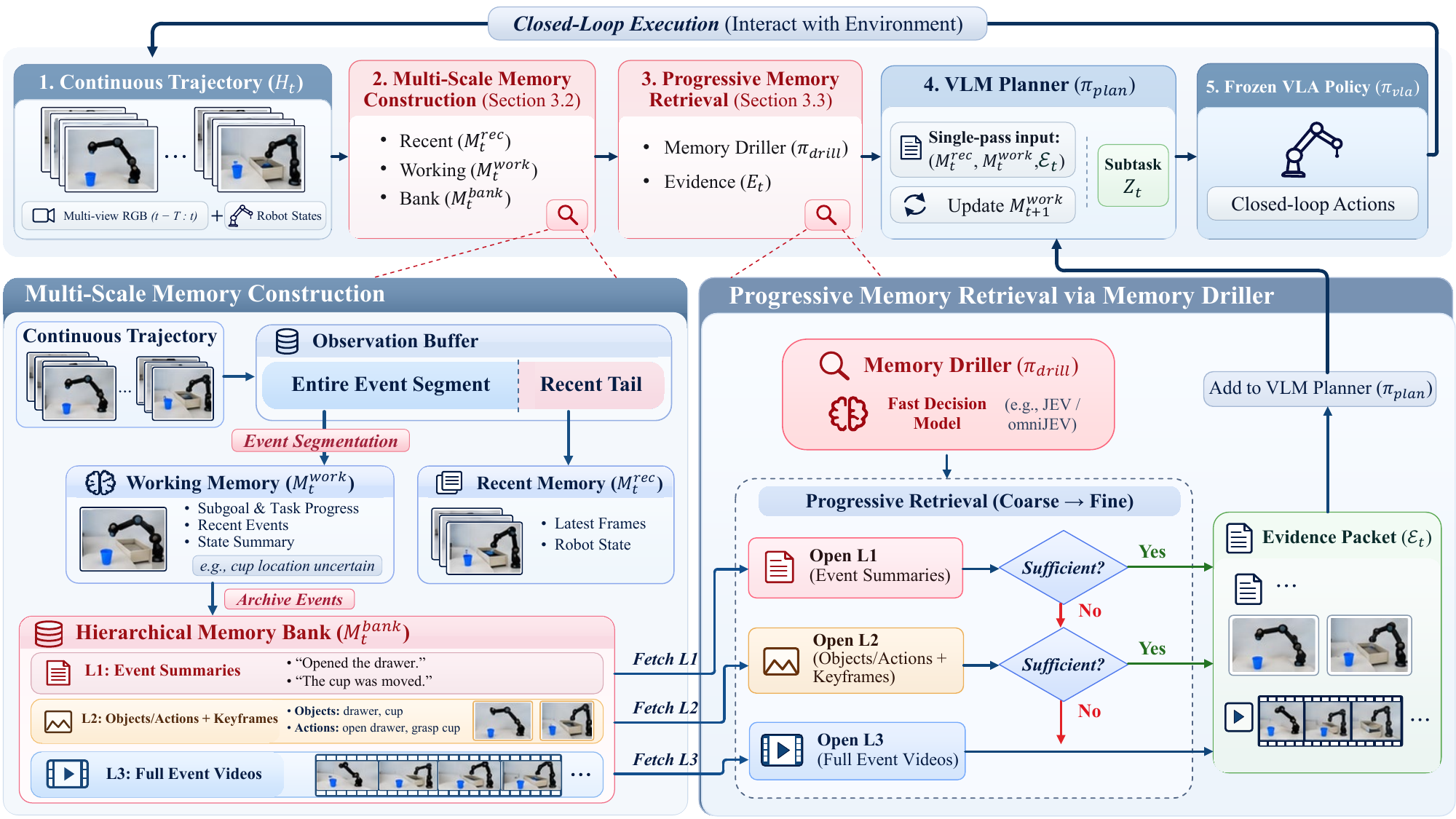}
  \caption{\textbf{Overview of the DrillMem framework.}
  \textbf{Top:} Memory construction and retrieval supply an Evidence Packet for single-pass VLM Planner inference and frozen VLA Policy execution.
  \textbf{Bottom-left:} The Observation Buffer feeds Recent Memory, Working Memory, and the Hierarchical Memory Bank (\cref{sec:method_storage}).
  \textbf{Bottom-right:} The Memory Driller progressively inspects aligned L1--L3 views and stops at judged sufficiency or retrieval limits (\cref{sec:method_retrieval}).}
  \label{fig:framework}
\end{figure*}

% -------------------------------------------------------------------------
% 3.1 Problem Setup and Overview
% -------------------------------------------------------------------------
\subsection{Problem Setup and Overview}
\label{sec:method_overview}

\noindent\textbf{Problem Setup.}
We consider long-horizon robotic manipulation under a natural-language instruction $g$. At planning turn $t$, the causal history is $\mathcal{H}_t = \{(o_\tau, a_\tau)\}_{\tau=0}^{N_t-1}$, with $N_t$ elapsed interaction steps and continuous actions $a_\tau$. Each observation $o_\tau = (I_\tau^{\text{agent}}, I_\tau^{\text{wrist}}, q_\tau)$ contains third-person and wrist RGB images and proprioception $q_\tau$ (joint states, end-effector pose and velocity, and gripper opening). Under partial observability---such as occluded receptacles, visual blind spots, and multi-stage object relocations---$o_{N_t-1}$ alone cannot determine the next correct action.

\noindent\textbf{Overview of the DrillMem Pipeline.}
As illustrated in \cref{fig:framework}, DrillMem decouples memory retrieval from high-level deliberation to preserve full history, match evidence granularity, and reduce planning overhead.
Write-time summarization cannot anticipate which fine-grained visual evidence future subtasks will require. The memory bank therefore retains complete trajectories, while retrieval selects only the evidence relevant to the current decision.
Continuous trajectories $\mathcal{H}_t$ enter an observation buffer $\mathcal{B}_t$ that maintains \textbf{Recent Memory} ($\mathcal{M}_t^{\text{rec}}$), \textbf{Working Memory} ($\mathcal{M}_t^{\text{work}}$), and the \textbf{Hierarchical Memory Bank} ($\mathcal{M}_t^{\text{bank}}$; \cref{sec:method_storage}).
A lightweight \textbf{Memory Driller} ($\pi_{\text{drill}}$) retrieves historical information as a compact \textbf{Evidence Packet} ($\mathcal{E}_t$; \cref{sec:method_retrieval}):
    \begin{equation}
        \mathcal{E}_t = \text{ProgressiveRetrieve}\big(\pi_{\text{drill}};\, g, \mathcal{M}_t^{\text{work}}, \mathcal{M}_t^{\text{bank}}\big).
        \label{eq:retrieval_stage}
    \end{equation}
The Memory Driller screens candidate events and progressively opens L1--L3 views, halting when evidence is judged sufficient or retrieval limits are reached.
The \textbf{VLM Planner} ($\pi_{\text{plan}}$) receives $\mathcal{E}_t$ alongside Recent Memory $\mathcal{M}_t^{\text{rec}}$ and Working Memory $\mathcal{M}_t^{\text{work}}$ in a single planning call. It evaluates recent execution, updates task beliefs to produce $\mathcal{M}_{t+1}^{\text{work}}$, and generates subtask $z_t$. A parameter-frozen \textbf{VLA Policy} ($\pi_{\text{vla}}$) then executes reactive actions conditioned on instantaneous observations:
    \begin{align}
        (z_t, \mathcal{M}_{t+1}^{\text{work}}) &= \pi_{\text{plan}}\big(g, \mathcal{M}_t^{\text{rec}}, \mathcal{M}_t^{\text{work}}, \mathcal{E}_t\big), \label{eq:planning_stage} \\
        a_\tau &\sim \pi_{\text{vla}}(\cdot \mid o_\tau, z_t). \label{eq:vla_execution}
    \end{align}

% -------------------------------------------------------------------------
% 3.2 Hierarchical Memory Storage
% -------------------------------------------------------------------------
\subsection{Hierarchical Memory Storage}
\label{sec:method_storage}

Continuous interaction transitions $\mathcal{H}_t$ stream into an \textbf{Observation Buffer} ($\mathcal{B}_t$).
When the buffer reaches its window length, it is split into:
\begin{enumerate}
    \item \textit{Buffer Tail}: The tail forms \textbf{Recent Memory} ($\mathcal{M}_t^{\text{rec}}$) and the overlap for the next sliding window.
    \item \textit{Earlier Segment}: Online \textbf{Event Segmentation} samples anchor frames at subtask transitions and gripper state changes. A dedicated vision-language model partitions this segment into semantic events, stitching multi-window events via continuation identifiers. New events first update \textbf{Working Memory} ($\mathcal{M}_t^{\text{work}}$) to track active task progress, and are subsequently archived into the \textbf{Hierarchical Memory Bank} ($\mathcal{M}_t^{\text{bank}}$).
\end{enumerate}

Recent Memory preserves local perceptual continuity across execution cycles, while Working Memory maintains a compact symbolic representation of the ongoing task:
\begin{itemize}
    \item \textbf{Recent Memory ($\mathcal{M}_t^{\text{rec}}$):} It retains the latest multi-camera observation $o_{N_t-1}$, boundary frames from the preceding execution cycle, and robot proprioception (end-effector pose, velocity, and gripper opening). This supplies the VLM Planner with current perceptual context without appending extended raw trajectories.
    \item \textbf{Working Memory ($\mathcal{M}_t^{\text{work}}$):} Distilled from consolidated events and planning transitions, it tracks four components under a bounded token budget: (i)~\textit{Active Subgoal}: the current subtask objective $z_{t-1}$ and recent transition status; (ii)~\textit{Task Progress Tracking}: milestones marked \textit{Confirmed} (substantiated by visual evidence), \textit{Inferred} (extrapolated from dispatched action chunks), or \textit{Uncertain} (occluded, ambiguous, or pending verification); (iii)~\textit{Cross-Subtask Facts}: spatial and relational facts (\eg, identified object-receptacle pairings) linked to event identifiers; and (iv)~\textit{Execution Feedback}: history of recent execution attempts and consecutive step counts without visual progress, which trigger memory re-inspection.
\end{itemize}

\noindent\textbf{Hierarchical Memory Bank ($\mathcal{M}_t^{\text{bank}}$).}
$\mathcal{M}_t^{\text{bank}} = \{e_i\}_{i=1}^{M_t}$ archives complete historical trajectories as an event-centric pyramid.
Each semantic event $e_i$ exposes three aligned views bound by synchronized timestamps $[T_i^{\text{start}}, T_i^{\text{end}}]$ and a unique event identifier:
\begin{itemize}
    \item \textit{Level 1: Event Summaries ($e_i^{\text{L1}}$)}: High-level text records action intent, temporal interval $[T_i^{\text{start}}, T_i^{\text{end}}]$, and observed outcomes, serving as a semantic entry point for rapid event localization.
    \item \textit{Level 2: Objects/Actions + Keyframes ($e_i^{\text{L2}}$)}: Structured entities, state transitions, and synchronized multi-view keyframes before, during, and after manipulation support object identity and spatial layout verification.
    \item \textit{Level 3: Full Event Videos ($e_i^{\text{L3}}$)}: Continuous temporal observation sequences and raw action transitions archived within $[T_i^{\text{start}}, T_i^{\text{end}}]$ retain the full event video. This provides fine-grained dynamic visual evidence when static keyframes leave the physical interaction ambiguous.
\end{itemize}

% -------------------------------------------------------------------------
% 3.3 Progressive Memory Retrieval via Memory Driller
% -------------------------------------------------------------------------
\subsection{Progressive Memory Retrieval via Memory Driller}
\label{sec:method_retrieval}

\noindent\textbf{On-Demand Retrieval Trigger.}
We adopt a visual decision model, OmniJev~\cite{omnijev2026}, as our lightweight Memory Driller. At planning turn $t$, the Memory Driller $\pi_{\text{drill}}$ inspects $g$ and $\mathcal{M}_t^{\text{work}}$, triggering retrieval under two conditions:
\begin{enumerate}
    \item \textit{Pending Precondition Facts}: The next subtask depends on historical facts missing or marked \textit{Uncertain} in $\mathcal{M}_t^{\text{work}}$ (\eg, placing an object into a previously visited container whose interior contents remain unverified).
    \item \textit{Execution Stagnation Feedback}: Repeated execution attempts show no visual progress, indicating a possible silent manipulation failure.
\end{enumerate}
When triggered, $\pi_{\text{drill}}$ uses keyword matching over L1 event summaries to select a sparse set of candidate events $\mathcal{C}_{\text{cand}}$.
If $\mathcal{M}_t^{\text{work}}$ provides sufficient certainty, it bypasses retrieval or reuses the valid evidence cache from turn $t-1$.

\noindent\textbf{Formulation of Progressive Retrieval.}
Retrieval over $\mathcal{C}_{\text{cand}}$ is a sequential decision process over $\mathcal{M}_t^{\text{bank}}$ with maximum step budget $K_{\text{max}}$.
Let $\mathcal{S}_t^{(k)}$ denote evidence accumulated up to step $k \in \{0, 1, \dots, K_{\text{max}}\}$, with $\mathcal{S}_t^{(0)} = \emptyset$.
At step $k<K_{\text{max}}$, $\pi_{\text{drill}}$ inspects the current information need and accumulated evidence to select a retrieval action $u_t^{(k)}$ from the action space $\mathcal{U} = \{\text{Open-L1}(e_i),\, \text{Open-L2}(e_i),\, \text{Open-L3}(e_i, \Delta \tau),\, \text{Terminate}\}$:
\begin{align}
    u_t^{(k)} &\sim \pi_{\text{drill}}\big(\cdot \mid g, \mathcal{M}_t^{\text{work}}, \mathcal{S}_t^{(k)}, \mathcal{C}_{\text{cand}}\big), \label{eq:retrieval_policy} \\
    \mathcal{S}_t^{(k+1)} &= \mathcal{S}_t^{(k)} \cup \text{Fetch}\big(\mathcal{M}_t^{\text{bank}}, u_t^{(k)}\big). \label{eq:evidence_accum}
\end{align}
Here, $\text{Open-L1}$ inspects an event's textual summary, $\text{Open-L2}$ retrieves structured entity states and synchronized keyframes, and $\text{Open-L3}$ retrieves temporally ordered frames from a video interval $\Delta \tau \subseteq [T_i^{\text{start}}, T_i^{\text{end}}]$. $\text{Terminate}$ ends collection, with $\text{Fetch}(\cdot,\text{Terminate})=\emptyset$.

\noindent\textbf{Coarse-to-Fine Multimodal Drilling.}
$\pi_{\text{drill}}$ evaluates evidence sufficiency (\textit{Sufficient?}) at each level:
\begin{itemize}
    \item \textbf{Step 1 --- Open L1 (Event Summaries):} $\pi_{\text{drill}}$ reviews candidate summaries for milestone progress or event ordering. For example, a summary recording that the upper drawer was opened and inspected can resolve whether this milestone is complete. If sufficient, retrieval terminates without loading visual tokens; if the candidate is irrelevant, $\pi_{\text{drill}}$ switches candidates without deeper expansion.
    \item \textbf{Step 2 --- Open L2 (Objects/Actions + Keyframes):} If L1 locates the event but lacks visual detail, $\pi_{\text{drill}}$ inspects structured object logs and synchronized keyframes to verify object identities, such as whether a target cup was present inside the opened drawer and its arrangement. Retrieval terminates when this evidence is sufficient.
    \item \textbf{Step 3 --- Open L3 (Full Event Videos):} If static keyframes remain ambiguous, $\pi_{\text{drill}}$ inspects a bounded video slice with action transitions to resolve temporal interactions, such as transient occlusions obscuring an interaction or slippage during release.
\end{itemize}

The event-aligned hierarchy provides an explicit path from L1 text through L2 keyframes to L3 video, allowing the Memory Driller to match the required modality and granularity incrementally rather than through a single free-form query.
With direct search-tool retrieval, each tool round invokes the primary VLM Planner on a multi-view context. DrillMem instead offloads intermediate inspection to the lightweight Memory Driller over compact representations ($\le 8$ frames). The VLM Planner receives the assembled Evidence Packet for planning, avoiding repeated primary-planner calls during retrieval.

\noindent\textbf{Termination and Evidence Packet Assembly.}
The evidence sufficiency gate assesses whether accumulated evidence grounds the next action decision. Retrieval terminates when this gate is satisfied, the budget $K_{\text{max}}$ is exhausted, or no legal read remains.
If the episodic archive lacks the requisite record due to interaction-time occlusion, $\pi_{\text{drill}}$ terminates with an explicit \textit{uncertainty flag}, allowing the VLM Planner to schedule active exploration (\eg, re-inspecting the receptacle).
Upon termination, $\mathcal{S}_t^{(k)}$ forms an \textbf{Evidence Packet} $\mathcal{E}_t$ containing textual facts, keyframe visual tokens, temporal video slices, and event citations.
To prevent visual context saturation, images are deduplicated against $\mathcal{M}_t^{\text{rec}}$ via image-content hashes, and token-length limits are enforced before single-pass injection into $\pi_{\text{plan}}$.
For memory construction details, OmniJev implementation, prompts, and Evidence Packet formats, see \cref{sec:supp_impl}.

% =========================================================================
% Section 4: Experiments (arXiv Preprint Version)
% =========================================================================
\begin{table*}[t]
  \centering
  \caption{\textbf{Five-seed results on RoboMemArena.} Controlled dual-system comparisons report five-seed averages (\texttt{seed=100}--\texttt{104}, 26 tasks per seed, 130 rollouts per method per planner); reference groups list published benchmark results. Best results within each planner group are bold.}
  \label{tab:main_robomemarena}
  \resizebox{\textwidth}{!}{%
  \begin{tabular}{l cc cc cc cc cc}
    \toprule
    \textbf{Method} & \multicolumn{2}{c}{\textbf{Transferring}} & \multicolumn{2}{c}{\textbf{Occlusion}} & \multicolumn{2}{c}{\textbf{Counting}} & \multicolumn{2}{c}{\textbf{Sequence}} & \multicolumn{2}{c}{\textbf{Overall Average}} \\
    \cmidrule(lr){2-3} \cmidrule(lr){4-5} \cmidrule(lr){6-7} \cmidrule(lr){8-9} \cmidrule(lr){10-11}
     & TSR $\uparrow$ & CSR $\uparrow$ & TSR $\uparrow$ & CSR $\uparrow$ & TSR $\uparrow$ & CSR $\uparrow$ & TSR $\uparrow$ & CSR $\uparrow$ & \textbf{TSR (\%)} $\uparrow$ & \textbf{CSR (\%)} $\uparrow$ \\
    \midrule
    \multicolumn{11}{l}{\textit{Single VLA Paradigm (Policy-based Memory)}} \\
    MemoryVLA~\cite{memoryvla2026} & 15.0 & 37.2 & 7.3 & 13.1 & 14.3 & 55.1 & 37.5 & 65.2 & 15.0 & 35.3 \\
    \midrule
    \multicolumn{11}{l}{\textit{Dual-System Paradigm (Preloaded Memory Baselines)}} \\
    MemER~\cite{memer2026} & 20.0 & 36.1 & 16.4 & 33.2 & 27.1 & 65.1 & 65.0 & 79.1 & 27.3 & 49.1 \\
    PrediMem~\cite{predimem2026} & 22.5 & 45.2 & 27.3 & 38.4 & 45.7 & 69.3 & 72.5 & 89.5 & 38.5 & 55.2 \\
    \midrule
    \multicolumn{11}{l}{\textit{Dual-System Evaluated with Planner: \textbf{\texttt{GPT-6-luna}} (5 Seeds)}} \\
    Full Context & 50.0 & 66.7 & 18.2 & 40.4 & 20.0 & 57.1 & 85.0 & 89.2 & 33.8 & 56.4 \\
    Direct Search-Tool Retrieval & 50.0 & 69.6 & 23.6 & 41.7 & 28.6 & 64.8 & 80.0 & 84.2 & 37.7 & 58.7 \\
    \rowcolor{accentblue!10}
    \textbf{DrillMem (Ours)} & \textbf{70.0} & \textbf{75.8} & \textbf{25.5} & \textbf{50.9} & \textbf{37.1} & \textbf{68.6} & \textbf{90.0} & \textbf{92.5} & \textbf{45.4} & \textbf{65.9} \\
    \midrule
    \multicolumn{11}{l}{\textit{Dual-System Evaluated with Planner: \textbf{\texttt{gemini-3.8-flash}} (5 Seeds)}} \\
    Full Context & 50.0 & 65.0 & 16.4 & 39.4 & 31.4 & 59.0 & \textbf{85.0} & 88.3 & 36.2 & 56.2 \\
    Direct Search-Tool Retrieval & 60.0 & 71.7 & 27.3 & \textbf{52.9} & 25.7 & 60.0 & 80.0 & 88.3 & 40.0 & 63.1 \\
    \rowcolor{accentblue!10}
    \textbf{DrillMem (Ours)} & \textbf{65.0} & \textbf{80.0} & \textbf{29.1} & 50.6 & \textbf{40.0} & \textbf{68.6} & 80.0 & \textbf{91.7} & \textbf{45.4} & \textbf{66.3} \\
    \bottomrule
  \end{tabular}%
  }
\end{table*}

\section{Experiments}
\label{sec:experiments}

We evaluate progressive memory access across three robotic manipulation benchmarks under fixed executors, followed by controlled comparisons of planning cost, hierarchical retrieval ablations, and qualitative planner decisions.

% -------------------------------------------------------------------------
% 4.1 Experimental Setup
% -------------------------------------------------------------------------
\subsection{Experimental Setup}
\label{sec:exp_setup}

\begin{figure}[t]
  \centering
  \includegraphics[width=\columnwidth]{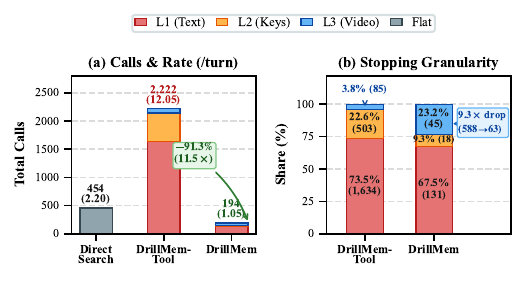}
  \caption{\textbf{Retrieval behavior.} (a) Total retrieval calls, with calls per planning turn in parentheses. (b) Stopping-level distribution, with counts in parentheses.}
  \label{fig:retrieval_analysis}
\end{figure}

\noindent\textbf{Benchmarks.}
RoboMemArena~\cite{predimem2026} contains 26 long-horizon manipulation tasks (averaging over 1000 control steps) in four memory-intensive suites: tracking relocated objects (\textit{Transferring}), recalling hidden states (\textit{Occlusion}), maintaining counts across repeated actions (\textit{Counting}), and preserving progress through ordered subtasks (\textit{Sequence}).
Main controlled RoboMemArena comparisons (\cref{tab:main_robomemarena}) average across five random seeds (\texttt{seed=100}--\texttt{104}, 130 rollouts per method per planner; per-task results are in \cref{sec:supp_multiseed}), while controlled efficiency profiling and component ablations (\cref{tab:efficiency_comparison,tab:ablation_hierarchy,fig:retrieval_analysis}) use the single-seed ablation protocol.

LIBERO-Pro-Long adopts the long-horizon subset (\texttt{libero\_10}) of LIBERO-PRO~\cite{liberopro2025, libero2023}, applying all five perturbation axes (\texttt{Swap}, \texttt{Object}, \texttt{Task}, \texttt{Env.}, and \texttt{Lan.}) to 10 multi-stage tasks (50 cases per seed) over five random seeds (\texttt{seed=0}--\texttt{4}, 250 rollouts per method per planner).

RoboMME~\cite{robomme2026} provides a complementary evaluation on ManiSkill3/SAPIEN spanning 16 tasks across four cognitive memory suites (4 tasks each): \textit{Counting} (temporal), \textit{Permanence} (spatial), \textit{Reference} (object), and \textit{Imitation} (procedural), including tasks conditioned on video demonstration prompts. We evaluate across five random seeds (\texttt{seed=0}--\texttt{4}, 10 episodes per task per seed; 800 rollouts per method).

\noindent\textbf{Models and baselines.}
On RoboMemArena and LIBERO-Pro-Long, we use \texttt{GPT-6-luna} and \texttt{gemini-3.8-flash} as high-level planners.
On RoboMME, all compared methods share the benchmark's official domain-adapted \texttt{Qwen3-VL-4B} (\texttt{SimpleSG}) VLM planner~\cite{robomme2026}, isolating the impact of external memory under a compact 4B planner while natively supporting video demonstration prompts.
The Memory Driller uses OmniJev-4B~\cite{omnijev2026}, an open-source omni-modal decision model fine-tuned from Qwen3.5-4B.
Within each planner group, controlled comparisons share a frozen $\pi_{0.5}$ executor: PrediMem fine-tuned $\pi_{0.5}$ on RoboMemArena, LIBERO fine-tuned $\pi_{0.5}$ on LIBERO-Pro-Long, and official \texttt{symbolic-simple-subgoal} $\pi_{0.5}$ on RoboMME.
The executor receives subtask instructions and produces actions from current observations; its parameters remain fixed across memory variants.
DrillMem constructs memory from interaction history and supplies retrieved evidence to the planner, with at most eight images per Memory Driller call.

\noindent\textbf{Comparisons.}
On RoboMemArena, we include the reported results of policy-memory MemoryVLA~\cite{memoryvla2026} and preloaded-memory MemER~\cite{memer2026} and PrediMem~\cite{predimem2026} as reference groups.
Our controlled baselines use the same planner, executor, and unified context settings within each group: Full Context appends trajectory frames with FIFO truncation, while Direct Search-Tool Retrieval obtains episodic keyframes through planner tool calls.
\cref{tab:efficiency_comparison} further compares working memory alone (WM Only) and planner-driven hierarchical retrieval (DrillMem-Tool) to examine the roles of the memory bank and retrieval controller.

\noindent\textbf{Metrics.}
Task success rate (TSR, or SR) measures full task completion, while cumulative success rate (CSR) captures intermediate subgoal completion. Because RoboMemArena averages 5.81 subtasks per task, CSR captures progress more finely than binary task success.
For LIBERO-Pro-Long and RoboMME, we report five-seed average success rates (\%) per suite and overall, alongside total successful rollouts (/250 and /800).
Efficiency metrics comprise retrieved historical images, prompt tokens (k), retrieval latency (s), and total planning latency (s), all per planning turn (up to five VLA calls).
The image count measures external retrieval rather than all images in a Full Context prompt.
For task specifications, checkpoints, budgets, and baseline details, see \cref{sec:supp_protocols}.

% -------------------------------------------------------------------------
% 4.2 Main Results
% -------------------------------------------------------------------------
\subsection{Main Results}
\label{sec:exp_main_results}

\begin{table*}[t]
  \centering
  \footnotesize
  \caption{\textbf{Five-seed results on LIBERO-Pro-Long and RoboMME.} \textbf{(a)} LIBERO-Pro-Long reports average success rate (\%) across five perturbation suites (\texttt{seed=0}--\texttt{4}, 50 cases per seed, 250 rollouts per method per planner) under a unified context protocol. \textbf{(b)} RoboMME reports average success rate (\%) across four cognitive memory suites using the compact \texttt{Qwen3-VL-4B} (\texttt{SimpleSG}) planner and frozen \texttt{symbolic-simple-subgoal} $\pi_{0.5}$ executor (\texttt{seed=0}--\texttt{4}, 10 episodes per task per seed, 800 rollouts per method). Best results within each planner group are bold.}
  \label{tab:main_libero_robomme}
  \begin{subtable}{\textwidth}
    \centering
    \caption{LIBERO-Pro-Long (shorter-horizon distribution-shift benchmark, 5 seeds)}
    \label{tab:main_libero}
    \renewcommand{\arraystretch}{1.08}
    \setlength{\tabcolsep}{7.5pt}
    \resizebox{\textwidth}{!}{%
    \begin{tabular}{l ccccc c c}
      \toprule
      \textbf{Method} & \textbf{Swap (\%)} & \textbf{Object (\%)} & \textbf{Task (\%)} & \textbf{Env.\ (\%)} & \textbf{Lan.\ (\%)} & \textbf{Overall (\%)} & \textbf{Total (/250)} \\
      \midrule
      \rowcolor{black!5}
      \multicolumn{8}{l}{\textit{Planner: \texttt{GPT-6-luna}}} \\
      Full Context & 16.0 & \textbf{66.0} & \textbf{28.0} & 54.0 & \textbf{80.0} & 48.8 & 122/250 \\
      Direct Search-Tool Retrieval & \textbf{18.0} & \textbf{66.0} & \textbf{28.0} & \textbf{58.0} & \textbf{80.0} & \textbf{50.0} & \textbf{125/250} \\
      \rowcolor{accentblue!10}
      \textbf{DrillMem (Ours)} & \textbf{18.0} & \textbf{66.0} & \textbf{28.0} & \textbf{58.0} & \textbf{80.0} & \textbf{50.0} & \textbf{125/250} \\
      \midrule
      \rowcolor{black!5}
      \multicolumn{8}{l}{\textit{Planner: \texttt{gemini-3.8-flash}}} \\
      Full Context & \textbf{18.0} & 62.0 & \textbf{28.0} & \textbf{58.0} & \textbf{80.0} & 49.2 & 123/250 \\
      Direct Search-Tool Retrieval & \textbf{18.0} & 66.0 & \textbf{28.0} & \textbf{58.0} & \textbf{80.0} & 50.0 & 125/250 \\
      \rowcolor{accentblue!10}
      \textbf{DrillMem (Ours)} & \textbf{18.0} & \textbf{68.0} & \textbf{28.0} & \textbf{58.0} & \textbf{80.0} & \textbf{50.4} & \textbf{126/250} \\
      \bottomrule
    \end{tabular}%
    }
  \end{subtable}

  \vspace{6pt}

  \begin{subtable}{\textwidth}
    \centering
    \caption{RoboMME (cognitive memory benchmark with compact 4B planner, 5 seeds)}
    \label{tab:main_robomme}
    \renewcommand{\arraystretch}{1.08}
    \setlength{\tabcolsep}{9.5pt}
    \resizebox{\textwidth}{!}{%
    \begin{tabular}{l cccc c c}
      \toprule
      \textbf{Method} & \textbf{Counting (\%)} & \textbf{Permanence (\%)} & \textbf{Reference (\%)} & \textbf{Imitation (\%)} & \textbf{Overall (\%)} & \textbf{Total (/800)} \\
      \midrule
      \rowcolor{black!5}
      \multicolumn{7}{l}{\textit{Planner: \texttt{Qwen3-VL-4B} (\texttt{SimpleSG})}} \\
      Full Context & \textbf{42.5} & 10.5 & 25.5 & 4.0 & 20.6 & 165/800 \\
      Direct Search-Tool Retrieval & 25.0 & \textbf{16.0} & 15.0 & 3.5 & 14.9 & 119/800 \\
      \rowcolor{accentblue!10}
      \textbf{DrillMem (Ours)} & 37.5 & 11.5 & \textbf{26.0} & \textbf{15.5} & \textbf{22.6} & \textbf{181/800} \\
      \bottomrule
    \end{tabular}%
    }
  \end{subtable}
\end{table*}

\begin{table*}[t]
  \centering
  \caption{\textbf{Memory access ablations and planning efficiency on RoboMemArena} (single-seed controlled ablation protocol). Images, tokens, and latencies are per planning turn.}
  \label{tab:efficiency_comparison}
  \resizebox{\textwidth}{!}{%
  \begin{tabular}{l ccc cccc cc}
    \toprule
    \textbf{Variant} & \multicolumn{3}{c}{\textbf{Memory Configuration}} & \multicolumn{4}{c}{\textbf{Context Overhead \& Latency}} & \multicolumn{2}{c}{\textbf{RoboMemArena}} \\
    \cmidrule(lr){2-4} \cmidrule(lr){5-8} \cmidrule(lr){9-10}
     & $\mathcal{M}_t^{\text{work}}$ & $\mathcal{M}_t^{\text{bank}}$ & \textbf{Access Mechanism} & \textbf{Ret. Imgs/Turn} $\downarrow$ & \textbf{Tokens (k)} $\downarrow$ & \textbf{Ret. (s)} $\downarrow$ & \textbf{Plan (s)} $\downarrow$ & \textbf{TSR (\%)} $\uparrow$ & \textbf{CSR (\%)} $\uparrow$ \\
    \midrule
    \multicolumn{10}{l}{\textit{Evaluated with Planner: \textbf{\texttt{GPT-6-luna}}}} \\
    Full Context & \ding{55} & \ding{55} & Frames + FIFO & 0.00 & 191.1 \scriptsize{(+2096.6\%)} & 0.00 & 6.33 \scriptsize{(+147.3\%)} & 30.8 & 54.5 \\
    WM Only & \ding{51} & \ding{55} & No Retrieval & 0.00 & \textbf{6.9} \scriptsize{(-20.7\%)} & 0.00 & \textbf{1.58} \scriptsize{(-38.3\%)} & 38.5 & 58.0 \\
    Direct Search & \ding{51} & \ding{51} & Keyframe Search & 11.30 & 11.7 \scriptsize{(+34.5\%)} & 1.92 & 3.27 \scriptsize{(+27.7\%)} & 30.8 & 54.2 \\
    DrillMem-Tool & \ding{51} & \ding{51} & Planner Tool Calls & 13.75 & 13.7 \scriptsize{(+57.5\%)} & 2.27 & 4.36 \scriptsize{(+70.3\%)} & 38.5 & 56.3 \\
    \rowcolor{accentblue!10}
    \textbf{DrillMem} & \ding{51} & \ding{51} & \textbf{L1$\to$L3 via $\pi_{\text{drill}}$} & \textbf{2.20} & 8.7 & \textbf{0.36} & 2.56 & \textbf{46.2} & \textbf{65.4} \\
    \midrule
    \multicolumn{10}{l}{\textit{Evaluated with Planner: \textbf{\texttt{gemini-3.8-flash}}}} \\
    Full Context & \ding{55} & \ding{55} & Frames + FIFO & 0.00 & 248.2 \scriptsize{(+666.0\%)} & 0.00 & 7.64 \scriptsize{(+70.2\%)} & 42.3 & 56.2 \\
    WM Only & \ding{51} & \ding{55} & No Retrieval & 0.00 & \textbf{29.7} \scriptsize{(-8.3\%)} & 0.00 & \textbf{4.16} \scriptsize{(-7.3\%)} & 42.3 & 53.6 \\
    Direct Search & \ding{51} & \ding{51} & Keyframe Search & 8.55 & 58.9 \scriptsize{(+81.8\%)} & 6.78 & 12.65 \scriptsize{(+181.7\%)} & 38.5 & 59.0 \\
    DrillMem-Tool & \ding{51} & \ding{51} & Planner Tool Calls & 9.50 & 60.8 \scriptsize{(+87.7\%)} & 5.80 & 11.31 \scriptsize{(+151.9\%)} & 38.5 & 61.9 \\
    \rowcolor{accentblue!10}
    \textbf{DrillMem} & \ding{51} & \ding{51} & \textbf{L1$\to$L3 via $\pi_{\text{drill}}$} & \textbf{1.85} & 32.4 & \textbf{0.25} & 4.49 & \textbf{46.2} & \textbf{65.8} \\
    \bottomrule
  \end{tabular}%
  }
\end{table*}

\noindent\textbf{Performance on RoboMemArena.}
Across five seeds (\cref{tab:main_robomemarena}), DrillMem achieves the highest overall TSR and CSR in both planner groups: $45.4\% / 65.9\%$ with \texttt{GPT-6-luna} and $45.4\% / 66.3\%$ with \texttt{gemini-3.8-flash}.
This improves TSR/CSR by $+7.7 / +7.2$\,pp (\texttt{GPT-6-luna}) and $+5.4 / +3.2$\,pp (\texttt{gemini-3.8-flash}) over Direct Search-Tool Retrieval, and by $+11.6 / +9.5$\,pp and $+9.2 / +10.1$\,pp over Full Context, while exceeding all published policy-memory and preloaded-memory references ($+6.9$ to $+30.4$\,pp TSR; $+10.7$ to $+31.0$\,pp CSR).
Notably, whereas baseline accuracy varies noticeably across planner families, DrillMem converges to matching overall TSR and nearly identical CSR under both planners, indicating that offloading retrieval control to the dedicated Memory Driller insulates evidence selection from planner-specific tool-calling habits.
Across suites, DrillMem leads every suite in both TSR and CSR under \texttt{GPT-6-luna}. Under \texttt{gemini-3.8-flash}, it leads \textit{Transferring} ($65.0\%/80.0\%$), \textit{Counting} ($40.0\%/68.6\%$), \textit{Occlusion} TSR ($29.1\%$), and \textit{Sequence} CSR ($91.7\%$), while Full Context edges out \textit{Sequence} TSR ($85.0\%$ vs.\ $80.0\%$) and Direct Search attains higher \textit{Occlusion} CSR ($52.9\%$ vs.\ $50.6\%$).
On \textit{Counting}, flat keyframe search trails Full Context in TSR under \texttt{gemini-3.8-flash} because isolated static frames cannot reliably distinguish repeated pouring motions, whereas DrillMem resolves temporal order via on-demand L3 slices.
\textit{Occlusion} remains the weakest suite for all methods ($25.5\%$ and $29.1\%$ TSR, a modest $+1.8$--$1.9$\,pp TSR margin over Direct Search), since occlusion can hide visual evidence even in history and DrillMem has no specialized occluded-state tracker. Full per-task five-seed results are reported in \cref{tab:supp_robomemarena_pertask} (\cref{sec:supp_multiseed}).

\noindent\textbf{Performance on LIBERO-Pro-Long.}
Under the unified five-seed protocol (\cref{tab:main_libero}), performance differences across memory methods on LIBERO-Pro-Long are substantially narrower than on RoboMemArena: DrillMem achieves $50.0\%$ ($125/250$) with \texttt{GPT-6-luna} and $50.4\%$ ($126/250$) with \texttt{gemini-3.8-flash}, matching Direct Search-Tool Retrieval ($50.0\%$ / $50.0\%$) and slightly exceeding Full Context ($48.8\%$ / $49.2\%$).
Unlike RoboMemArena trajectories that exceed 1000 control steps and routinely incur FIFO eviction, LIBERO-Pro-Long episodes are considerably shorter and rarely overflow the context window, while remaining errors on \texttt{Swap} and \texttt{Task} are largely governed by the shared frozen $\pi_{0.5}$ executor under distribution shift.
Accordingly, LIBERO-Pro-Long serves as a shorter-horizon check confirming no accuracy degradation under progressive retrieval, with DrillMem's advantage in this regime lying in context and planning efficiency.

\noindent\textbf{Performance on RoboMME.}
\cref{tab:main_robomme} evaluates memory access under a compact 4B planner (\texttt{Qwen3-VL-4B} \texttt{SimpleSG}).
A salient cross-benchmark pattern is that Direct Search-Tool Retrieval degrades sharply below Full Context ($14.9\%$ vs.\ $20.6\%$): because planner-driven search relies on the primary planner to formulate queries and filter keyframes, a capacity-limited 4B planner frequently retrieves mismatched frames that pollute its visual context.
By decoupling entry gating, sufficiency verification, and L1--L3 routing into the dedicated Memory Driller, DrillMem avoids this failure mode and achieves the highest overall success rate ($22.6\%$, $181/800$), ranking first on every individual seed.
Across the four cognitive memory suites, DrillMem's clearest gain arises in \textit{Imitation} (procedural memory: $15.5\%$ vs.\ $4.0\%$ Full Context and $3.5\%$ Direct Search, nearly $4\times$), where reproducing demonstrated trajectories requires fine-grained spatiotemporal detail recovered via L2 keyframes and L3 video slices.
On \textit{Reference} (object memory), DrillMem ($26.0\%$) slightly edges out Full Context ($25.5\%$) while outperforming Direct Search by $+11.0$\,pp.
Conversely, \textit{Counting} primarily relies on compact symbolic repetition tracking, where additional retrieved frames can compete with the 4B planner's limited attention budget ($37.5\%$ vs.\ $42.5\%$ Full Context); on \textit{Permanence}, DrillMem slightly exceeds Full Context ($11.5\%$ vs.\ $10.5\%$), while tasks solvable from a single pre-occlusion keyframe favor Direct Search ($16.0\%$), though this advantage does not generalize to procedural or referential suites.

\begin{table}[t]
  \centering
  \small
  \caption{\textbf{Memory hierarchy and sufficiency gate ablations} on RoboMemArena with \texttt{GPT-6-luna} (single-seed ablation protocol).}
  \label{tab:ablation_hierarchy}
  \resizebox{\columnwidth}{!}{%
  \begin{tabular}{l cc cc}
    \toprule
    \textbf{Variant} & \textbf{Levels} & \textbf{Gate} &  \textbf{TSR} $\uparrow$ & \textbf{CSR} $\uparrow$ \\
    \midrule
    WM Only & None & — & 38.5 & 58.0 \\
    L1 Only & L1 & \ding{51} & 42.3 & 58.2 \\
    L1+L2 & L1--L2 & \ding{51} & 42.3 & 61.6 \\
    Forced L3 & L1--L3 & \ding{55} & 38.5 & 60.3 \\
    \rowcolor{accentblue!10}
    \textbf{DrillMem} & \textbf{L1--L3} & \ding{51} & \textbf{46.2} & \textbf{65.4} \\
    \bottomrule
  \end{tabular}%
  }
\end{table}

\begin{figure*}[t]
  \centering
  \includegraphics[width=\textwidth]{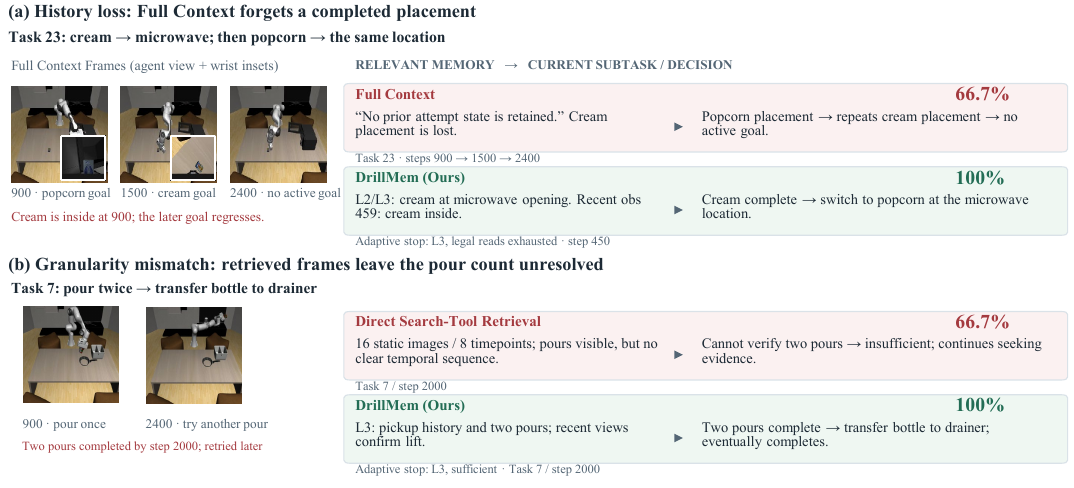}
  \caption{\textbf{Memory-guided decisions on RoboMemArena.} (a) History loss. (b) Granularity mismatch. Scores denote single-rollout CSR.}
  \label{fig:case_study}
\end{figure*}

% -------------------------------------------------------------------------
% 4.3 Ablation Study and Efficiency Analysis
% -------------------------------------------------------------------------
\subsection{Ablation Study and Efficiency Analysis}
\label{sec:exp_efficiency}

\noindent\textbf{Memory access ablations.}
\cref{tab:efficiency_comparison} separates compact state tracking, external retrieval, and control of the retrieval loop.
Working memory alone substantially reduces the prompt size of Full Context, but yields lower task success than DrillMem under both planners.
It maintains summarized progress without allowing retrospective visual inspection.
Direct Search adds keyframe access, while DrillMem-Tool makes the hierarchy available through repeated primary-planner tool calls.
DrillMem outperforms both retrieval variants in overall completion with lower planning latency.
This comparison supports assigning evidence selection to the dedicated Memory Driller, beyond simply adding an external memory bank.
Parenthesized values denote percentage differences from DrillMem within each planner group.

\noindent\textbf{Planning efficiency.}
Relative to Full Context, DrillMem reduces prompt tokens by 95.4\% and 86.9\%, respectively, while improving task success.
Total planning latency decreases by 59.6\% and 41.2\% relative to Full Context, and by 21.7\% and 64.5\% relative to Direct Search.
Retrieval latency and historical image loading also decrease, consistent with keeping intermediate evidence inspection outside the primary planner's context.
The resulting Evidence Packet permits a single planner pass after retrieval.
Working memory alone uses fewer prompt tokens than DrillMem, but the additional historical access improves task completion.
DrillMem therefore improves the measured performance--latency balance over planner-driven retrieval.

% -------------------------------------------------------------------------
% 4.4 Hierarchical Retrieval Analysis
% -------------------------------------------------------------------------
\subsection{Hierarchical Retrieval Analysis}
\label{sec:exp_ablations}

\noindent\textbf{Evidence granularity and stopping.}
\cref{tab:ablation_hierarchy} restricts the available memory levels or removes the sufficiency gate under \texttt{GPT-6-luna}.
L1 summaries raise TSR from 38.5\% to 42.3\% over working memory alone, consistent with retaining a searchable record of completed events.
Adding L2 keyframes raises CSR from 58.2\% to 61.6\%, while TSR remains at 42.3\%.
The full model further raises TSR to 46.2\% and CSR to 65.4\%, improving over L1+L2 by 3.9 and 3.8 percentage points, respectively.
Removing early stopping and forcing L3 on every query instead lowers TSR by 7.7 percentage points and CSR by 5.1 points.
The useful distinction is thus whether deeper evidence is needed for the current decision, rather than how much video is retrieved.

\noindent\textbf{Observed retrieval behavior.}
DrillMem stops at L1 for 67.5\% of retrievals and makes 91.3\% fewer retrievals in total than DrillMem-Tool (\cref{fig:retrieval_analysis}).
Most retrievals terminate at L1 without loading historical images.
The remaining queries reach L2 or L3, preserving access to visual detail when summaries are insufficient.
Together with the forced-L3 ablation, this behavior supports the intended coarse-to-fine strategy: use event summaries for routine progress checks and reserve temporal inspection for unresolved interactions.

% -------------------------------------------------------------------------
% 4.5 Qualitative Analysis and Case Studies
% -------------------------------------------------------------------------
\subsection{Qualitative Analysis and Case Studies}
\label{sec:exp_qualitative}

\noindent\textbf{Failure Case 1: History Loss.}
Task~23 requires placing cream in a microwave and then moving popcorn to the same location (\cref{fig:case_study}a).
Full Context initially pursues popcorn placement but later returns to the earlier cream-placement goal, losing the dependency between completed and pending subtasks.
DrillMem combines retrieved L2/L3 history with recent observations confirming the cream inside the microwave, then switches to popcorn.
This illustrates how a persistent event record can preserve a completed milestone when the current task depends on an earlier placement.

\noindent\textbf{Failure Case 2: Granularity Mismatch.}
In Task~7, Direct Search retrieves static keyframes but cannot establish the temporal order of two pouring events, leaving their completion unresolved (\cref{fig:case_study}b).
DrillMem retrieves L3 temporal evidence to recover the two pours in sequence and confirm that both are complete.
The planner then advances to transferring the bottle to the drainer.
Here the required fact is a completed action sequence, rather than the bottle's appearance at an isolated timepoint.
Additional case studies cover baseline history loss, granularity mismatch, and DrillMem successes (see \cref{sec:supp_case_studies}).

\FloatBarrier

% =========================================================================
% Section 5: Conclusion (arXiv Preprint Version)
% =========================================================================

\section{Conclusion}
\label{sec:conclusion}

We presented DrillMem, which preserves the full observation history for long-horizon robotic manipulation and retrieves evidence progressively from a Hierarchical Memory Bank.
Its lightweight Memory Driller adapts retrieval granularity within a bounded budget, providing a compact Evidence Packet for single-pass VLM planning.
Across five-seed evaluations, DrillMem achieves higher overall task success than full-context and direct-retrieval baselines on long-horizon RoboMemArena and compact-planner RoboMME, matches baseline accuracy without degradation on shorter-horizon LIBERO-Pro-Long, and substantially reduces context overhead and total planning latency on RoboMemArena.
These results support matching retrieval depth to decision-specific evidence needs while decoupling memory inspection from high-level planning.

\section{LLM Usage Statement}
\label{sec:LLM Usage Statement}

We used ChatGPT to polish the language and improve the clarity of the manuscript. All revisions were carefully reviewed by the authors, who are responsible for the content of the manuscript.

{
    \small
    \bibliographystyle{ieeenat_fullname}
    \bibliography{main}
}

\maketitleappendix

% Local float layout and visual styling helpers
\setlength{\dblfloatsep}{10pt plus 2pt minus 2pt}
\setlength{\dbltextfloatsep}{12pt plus 2pt minus 2pt}
\setlength{\floatsep}{10pt plus 2pt minus 2pt}
\setlength{\textfloatsep}{12pt plus 2pt minus 2pt}
\renewcommand{\dbltopfraction}{0.88}
\renewcommand{\topfraction}{0.88}
\renewcommand{\bottomfraction}{0.75}
\renewcommand{\textfraction}{0.10}
\renewcommand{\floatpagefraction}{0.72}
\renewcommand{\dblfloatpagefraction}{0.72}
\providecommand{\suppframe}[2][0.99\textwidth]{{\setlength{\fboxsep}{0pt}\setlength{\fboxrule}{0.4pt}\color{black!35}\fbox{\includegraphics[width=#1]{#2}}}}

% =========================================================================
% Appendix A: Implementation Details and Closed-Loop Execution
% =========================================================================
\section{Implementation Details and Closed-Loop Execution}
\label{sec:supp_impl}

This section provides implementation details of our closed-loop execution pipeline (\cref{sec:supp_closed_loop}), online multi-scale memory construction (\cref{sec:supp_memory_construction}), progressive retrieval via the Memory Driller (\cref{sec:supp_driller}), and complete prompt templates with example JSON payloads (\cref{sec:supp_prompts}). Concrete hyperparameter values and budget settings are summarized in \cref{sec:supp_hyperparams_sec}.

% -------------------------------------------------------------------------
% A.1 Closed-Loop Execution
% -------------------------------------------------------------------------
\subsection{Closed-Loop Execution}
\label{sec:supp_closed_loop}

\noindent\textbf{Hierarchical Scheduling and Execution Units.}
DrillMem operates over a two-timescale closed-loop hierarchy that couples high-level deliberation by the VLM Planner ($\pi_{\text{plan}}$) with reactive control by the frozen VLA Policy ($\pi_{\text{vla}}$).
At the start of high-level planning turn $t$ (after $N_t$ elapsed environment steps), $\pi_{\text{plan}}$ receives the task instruction $g$, Recent Memory $\mathcal{M}_t^{\text{rec}}$, Working Memory $\mathcal{M}_t^{\text{work}}$, and the retrieved Evidence Packet $\mathcal{E}_t$ in a single forward pass (\cref{eq:planning_stage}). It outputs an updated working memory state $\mathcal{M}_{t+1}^{\text{work}}$, a single atomic subtask instruction $z_t$, and an execution control mode $c_t \in \{\texttt{execute}, \texttt{continue}\}$ (where $\texttt{continue}$ retains the active instruction $z_t = z_{t-1}$).

Once $z_t$ is issued, the execution scheduler holds $z_t$ fixed for up to $N$ consecutive invocations of $\pi_{\text{vla}}$, indexed by chunk $m \in \{1, \dots, N\}$.
Crucially, sharing $z_t$ across $N$ chunks does not mean replaying an open-loop action sequence. At the start of each chunk $m$, the executor captures the latest multi-view observation and proprioceptive state $o_{\tau_{t,m}} = (I_{\tau_{t,m}}^{\text{agent}}, I_{\tau_{t,m}}^{\text{wrist}}, q_{\tau_{t,m}})$ at environment step $\tau_{t,m}$ and queries $\pi_{\text{vla}}$ to predict a fresh action chunk of horizon $H$:
\begin{equation}
  \begin{aligned}
    \mathbf{A}_{t,m} &= \big(a_{\tau_{t,m}},\, \dots,\, a_{\tau_{t,m}+H-1}\big) \\
    &\sim \pi_{\text{vla}}\big(\cdot \mid o_{\tau_{t,m}}, z_t\big).
  \end{aligned}
  \label{eq:supp_chunk_exec}
\end{equation}
Each action $a_\tau \in \mathbf{A}_{t,m}$ is executed sequentially in the environment for up to $H$ control steps before chunk $m+1$ is inferred from the updated observation. A standard planning turn therefore executes at most $N$ VLA calls and $NH$ environment control steps before returning to $\pi_{\text{plan}}$ for turn $t+1$.

\noindent\textbf{Early Return and Execution Feedback.}
To avoid redundant control steps after a discrete primitive finishes, the executor monitors an early-return predicate after each environment step $\tau$.
For explicit gripper open or close instructions, let $q_\tau^{\text{grip}} \in \mathbb{R}^2$ denote the finger-joint position vector and $q_{\text{target}}^{\text{grip}} \in \mathbb{R}^2$ the target opening configuration. Chunk execution terminates early when both finger joints remain within tolerance $\epsilon_{\text{grip}}$ of the target for $h_{\text{hold}}$ consecutive control steps:
\begin{equation}
    \big\|q_{\tau - j}^{\text{grip}} - q_{\text{target}}^{\text{grip}}\big\|_\infty \le \epsilon_{\text{grip}}, \quad \forall j \in \{0, \dots, h_{\text{hold}}-1\}.
    \label{eq:supp_early_stop}
\end{equation}
When \cref{eq:supp_early_stop} is satisfied, the remaining steps of the active chunk and the remaining chunks of turn $t$ are truncated, returning control immediately to $\pi_{\text{plan}}$.
Upon completing turn $t$ (either after $N$ chunks or via early return), the executor compiles an execution summary containing the executed control step count $\Delta N_t = N_{t+1} - N_t$, the boundary transition indices $[N_t, N_{t+1}-1]$, and the return status. This feedback is provided to $\pi_{\text{plan}}$ at turn $t+1$ to evaluate attempt progress and update the consecutive no-progress counter in $\mathcal{M}_{t+1}^{\text{work}}$.

\noindent\textbf{Planner Output Protocol.}
To enforce grounded belief updates before dispatching $z_t$, $\pi_{\text{plan}}$ outputs ten structured plain-text fields per turn. Every milestone completion claim or cross-subtask fact update must cite observation indices or \texttt{[mem ...]} event identifiers present in the current input. The full system prompt and ten-field output format for $\pi_{\text{plan}}$ are provided in \cref{fig:supp_planner_prompt} (\cref{sec:supp_prompts}).

% -------------------------------------------------------------------------
% A.2 Online Memory Construction
% -------------------------------------------------------------------------
\subsection{Online Memory Construction}
\label{sec:supp_memory_construction}

\noindent\textbf{Sliding-Window Event Segmentation and Consolidation.}
During rollout execution, all raw observations and actions $\mathcal{H}_t = \{(o_\tau, a_\tau)\}_{\tau=0}^{N_t-1}$ are recorded in an episodic archive and streamed into the rolling Observation Buffer $\mathcal{B}_t$.
Let $P_t \le N_t$ denote the published indexing frontier in $\mathcal{M}_t^{\text{bank}}$, $B$ the buffer window capacity, and $O$ the window overlap length.
Whenever the unindexed trajectory reaches $N_t - P_t \ge B$ at a chunk boundary (or upon episode completion), online event segmentation is triggered over the consolidation window $[C_t, E_t)$, defined by:
\begin{equation}
  \begin{aligned}
    E_t &= \min(N_t,\, P_t + B), \quad Q_t = E_t - O, \\
    C_t &= \max(0,\, P_t - O).
  \end{aligned}
  \label{eq:supp_window_bounds}
\end{equation}
This partitions the active window into three intervals: (i)~the leading overlap $[C_t, P_t)$, which provides visual continuity with the last active event; (ii)~the publish interval $[P_t, Q_t)$, which is segmented and committed to $\mathcal{M}_t^{\text{bank}}$; and (iii)~the unindexed buffer tail $[Q_t, E_t)$, which remains in Recent Memory $\mathcal{M}_t^{\text{rec}}$ and serves as the leading overlap for the next window.

To construct the writer input over $[C_t, E_t)$, the system samples anchor timepoints at the window and publish boundaries ($C_t, P_t, Q_t, E_t$), subtask instruction transitions, and gripper state changes, filling the remaining visual budget with uniformly spaced observations across uncovered sub-intervals.
A vision-language memory writer (sharing the same VLM backbone as $\pi_{\text{plan}}$) receives these dual-view anchor frames, sampled proprioceptive states, and dispatched action intents, and partitions $[P_t, Q_t)$ into an ordered, gapless sequence of semantic events $\{e_i\}$ along legal anchor boundaries.
For each event $e_i$ spanning $[T_i^{\text{start}}, T_i^{\text{end}}]$, the writer simultaneously produces:
\begin{itemize}
    \item \textbf{Level 1 ($e_i^{\text{L1}}$):} A concise textual summary of the observed interaction, its temporal interval $[T_i^{\text{start}}, T_i^{\text{end}}]$, and the visually verified outcome (\eg, completed, in-progress, or \texttt{unknown}).
    \item \textbf{Level 2 ($e_i^{\text{L2}}$):} Structured lists of manipulated objects, observed actions, state transitions, and representative dual-camera keyframe indices selected from the segment.
    \item \textbf{Level 3 ($e_i^{\text{L3}}$):} Direct temporal indexing into the raw observation and action archive over $[T_i^{\text{start}}, T_i^{\text{end}}]$, enabling on-demand sub-interval video slicing without lossy re-summarization.
\end{itemize}
If an interaction extends across window boundaries, the first segment of the new window sets $\texttt{continues\_previous}=\texttt{true}$ to merge with the prior open event under a new revision, and the published frontier advances to $P_t \leftarrow Q_t$. The memory writer prompt and an example output JSON payload are given in \cref{fig:supp_writer_prompt}.

\noindent\textbf{Formats of Recent Memory, Working Memory, and Evidence Packet.}
At planning turn $t$, the planner context integrates three structured memory representations:
\begin{itemize}
    \item \textbf{Recent Memory ($\mathcal{M}_t^{\text{rec}}$):} Covers the unindexed trajectory suffix $[P_t, N_t)$ together with key boundary frames from turn $t-1$. Within a bounded base visual budget, $\mathcal{M}_t^{\text{rec}}$ selects the latest dual-camera observation $o_{N_t-1}$, the start and chunk-end boundary frames of the preceding turn, observation anchors cited in $\mathcal{M}_t^{\text{work}}$, and uniformly spaced frames from $[P_t, N_t)$, paired with robot proprioception $q_\tau$ and the execution step summary.
    \item \textbf{Working Memory ($\mathcal{M}_t^{\text{work}}$):} Maintained as a versioned JSON state across turns and rendered into a bounded text block ($\le 4000$ characters) for $\pi_{\text{plan}}$ and $\pi_{\text{drill}}$. It stores the active subgoal, cumulative progress with epistemic tags (\texttt{Observed}, \texttt{Inferred}, \texttt{Unknown}), cross-subtask facts linked to observation or event citations, and execution attempt feedback.
    \item \textbf{Evidence Packet ($\mathcal{E}_t$):} Assembled by $\pi_{\text{drill}}$ upon retrieval termination under causal cutoff $\tau < N_t$. It encapsulates cited L1/L2 text summaries (\texttt{[mem <event\_id> rev<r> L1|L2]}), selected L2/L3 visual frames indexed by \texttt{(obs\_id, camera, transform)}, uncovered temporal intervals, and the stopping reason. Before injection into $\pi_{\text{plan}}$, visual frames in $\mathcal{E}_t$ are deduplicated against $\mathcal{M}_t^{\text{rec}}$ using SHA-256 pixel-content hashes.
\end{itemize}
Example JSON payloads for Working Memory $\mathcal{M}_t^{\text{work}}$ and the Evidence Packet $\mathcal{E}_t$ are presented in \cref{fig:supp_memory_payloads}.

% -------------------------------------------------------------------------
% A.3 Memory Driller Implementation
% -------------------------------------------------------------------------
\subsection{Memory Driller Implementation}
\label{sec:supp_driller}

\noindent\textbf{OmniJev Background and Input--Output Formulation.}
We instantiate the lightweight Memory Driller ($\pi_{\text{drill}}$) with OmniJev-4B (v1.1)~\cite{omnijev2026}, an open-source omni-modal System-1 decision model designed for rapid, structured routing without autoregressive token generation.
Following its official technical specification~\cite{omnijev2026}, OmniJev-4B is built upon the \texttt{Qwen3.5-4B} vision-language backbone and trained via rank-32 LoRA alongside dedicated classification decision heads and ordinal scoring heads. Training optimizes proper probabilistic scoring losses over multimodal decision traces, followed by post-hoc temperature calibration on a held-out validation split.
At inference time, OmniJev accepts a multimodal state (an ordered multi-image visual panel and structured text context) paired with typed decision queries (\texttt{choice} for categorical option selection, \texttt{noul} for binary statement verification, and \texttt{score} for ordinal rating). In a single forward pass with zero generated tokens, the model outputs calibrated probability distributions over candidate choices, confidence scores, and a native abstention probability.

\noindent\textbf{Sparse Candidate Event Selection (L1 Retrieval).}
When progressive retrieval is triggered at turn $t$, $\pi_{\text{drill}}$ first screens $\mathcal{M}_t^{\text{bank}} = \{e_i\}_{i=1}^{M_t}$ (restricted to events published before the causal cutoff $T_i^{\text{start}} < N_t$) to form a sparse candidate set $\mathcal{C}_{\text{cand}}$.
We construct a lexical query token set $Q_t$ by normalizing and tokenizing the task instruction $g$, the active subgoal and tail state in $\mathcal{M}_t^{\text{work}}$, and any explicit historical inspection request from $\pi_{\text{plan}}$ (expanded with domain synonyms).
For each archived event $e_i$, let $W(e_i)$ denote the token set aggregated from its L1 summary $e_i^{\text{L1}}$ and L2 object mentions. Each event is scored via lexical Jaccard overlap:
\begin{equation}
    s(Q_t, e_i) = \frac{|Q_t \cap W(e_i)|}{\max\big(1,\, |Q_t \cup W(e_i)|\big)}.
    \label{eq:supp_l1_jaccard}
\end{equation}
Events with $s(Q_t, e_i) > 0$ are sorted in descending order of $s(Q_t, e_i)$ (breaking ties by start timestamp $T_i^{\text{start}}$) and paginated into top-$k$ candidate entries to form $\mathcal{C}_{\text{cand}}$.

\noindent\textbf{Progressive L1--L3 Sufficiency Judgment and Routing.}
Given $\mathcal{C}_{\text{cand}}$, $\pi_{\text{drill}}$ executes the sequential retrieval loop (\cref{eq:retrieval_policy,eq:evidence_accum}) under retrieval step budget $K_{\text{max}}$. Each event-level retrieval step inspects one distinct candidate event from $\mathcal{C}_{\text{cand}}$, whereas coarse-to-fine drilling across L1$\to$L2$\to$L3 within the same event does not consume an additional step; thus $K_{\text{max}}$ equivalently bounds both retrieval steps and distinct events inspected per turn.
At each decision point, an adapter constructs an ordered numbered image panel combining the latest dual-camera observation $o_{N_t-1}$ with sampled historical images from $\mathcal{S}_t^{(k)}$. The accompanying text context organizes the task, active goal, working memory, loaded evidence, candidate summaries, and panel image order into tagged sections.
All judgments are formulated as \texttt{choice} queries:
\begin{enumerate}
    \item \textbf{Need Gate and Entry Selection (\texttt{need\_gate} / \texttt{entry}):} If no prior cache is active and no explicit inspection request is pending, $\pi_{\text{drill}}$ first evaluates whether past event evidence is required (\texttt{need\_history} vs.\ \texttt{no\_history}). When history is required, \texttt{entry} selects a candidate event $e_i \in \mathcal{C}_{\text{cand}}$ to open at L1, requests the next candidate page (\texttt{more\_candidates}), or reuses/continues a valid packet from turn $t-1$ (\texttt{reuse\_cache} / \texttt{continue\_cache}).
    \item \textbf{L1 Sufficiency and Routing ($\text{Open-L1}(e_i)$):} Upon loading $e_i^{\text{L1}}$, $\pi_{\text{drill}}$ evaluates \texttt{l1\_sufficiency} (\texttt{sufficient} vs.\ \texttt{insufficient}) to judge whether the text summary establishes the required milestone or phase ordering. If \texttt{sufficient}, retrieval terminates immediately with zero historical image tokens. If \texttt{insufficient}, \texttt{l1\_route} chooses between expanding the current event to L2 (\texttt{same\_event\_detail}), loading an unread candidate for multi-phase queries (\texttt{unread\_candidate}), or terminating with an explicit uncertainty gap (\texttt{not\_found}).
    \item \textbf{L2 Sufficiency and Routing ($\text{Open-L2}(e_i)$):} After loading $e_i^{\text{L2}}$ (entity/action records and synchronized keyframes), $\pi_{\text{drill}}$ evaluates \texttt{l2\_sufficiency} to determine whether static visual evidence verifies object identity and spatial placement. If temporal order or continuous contact dynamics remain ambiguous (\texttt{insufficient}), \texttt{l2\_route} drills down to L3 (\texttt{same\_event\_detail}) or adds another candidate event (\texttt{unread\_candidate}).
    \item \textbf{L3 Slice Selection, Sufficiency, and Densification ($\text{Open-L3}(e_i, \Delta \tau)$):} To inspect $e_i^{\text{L3}}$ without loading the entire raw video, $[T_i^{\text{start}}, T_i^{\text{end}}]$ is partitioned into bounded temporal slices $\{\Delta \tau_m\}$. $\pi_{\text{drill}}$ selects a target interval via \texttt{l3\_slice}, loads a sparse overview of sequential dual-camera frames and action transitions, and evaluates \texttt{l3\_sufficiency}. If fine-grained motion between overview frames remains ambiguous, \texttt{l3\_route} either densifies frame sampling within the same slice (\texttt{densify}), shifts to another temporal slice (\texttt{next\_slice}), adds a complementary event (\texttt{add\_event}), or halts with the accumulated evidence and recorded gaps (\texttt{stop\_insufficient}).
\end{enumerate}
The OmniJev prompt templates and example input/output JSON payloads are provided in \cref{fig:supp_driller_prompt}.

% -------------------------------------------------------------------------
% A.4 Prompts and Example Payloads
% -------------------------------------------------------------------------
\subsection{Prompts and Example Payloads}
\label{sec:supp_prompts}

To keep all specifications self-contained without page splits, we collect the complete prompts, output formats, and example JSON payloads in \cref{fig:supp_planner_prompt,fig:supp_writer_prompt,fig:supp_memory_payloads,fig:supp_driller_prompt}. Specifically, \cref{fig:supp_planner_prompt} covers the VLM Planner ($\pi_{\text{plan}}$), and \cref{fig:supp_writer_prompt} covers the Memory Writer. \cref{fig:supp_memory_payloads} illustrates Working Memory ($\mathcal{M}_t^{\text{work}}$) and Evidence Packet ($\mathcal{E}_t$) payloads, while \cref{fig:supp_driller_prompt} presents the Memory Driller ($\pi_{\text{drill}}$) choice-query templates and input/output payloads.

\begin{figure*}[p]
  \centering
  \begin{minipage}[t]{0.488\textwidth}
    \vspace{0pt}
    {\footnotesize\textbf{(a) VLM Planner System Prompt}}
\begin{lstlisting}[basicstyle=\ttfamily\fontsize{6.8pt}{7.9pt}\selectfont,aboveskip=2pt,belowskip=2pt,framesep=3.5pt]
You are the planning agent for a robot performing one long task. Maintain the current subgoal from the persistent working memory, inspect only the task, memory, execution record, images, and proprioception shown in this request, and produce one next primitive for the VLA. Intent is not evidence. Treat uncertainty as uncertainty.

For an attempt assessment, progress requires visible evidence that the expected target effect changed in the intended direction. Compare the shown observations across the executed interval. For grasp, lift, carry and place actions, track the target object relative to both the gripper and fixed scene landmarks across displayed before/after observations.

Gripper qpos values are raw finger-joint readings associated with displayed observation IDs. Label conclusions from these readings as Inferred and cite their observation IDs. If object motion or contact is occluded or ambiguous, use result=unknown rather than no_progress. Use no_progress when the target remains visibly unchanged across the displayed interval.

If historical evidence could resolve an ambiguity, choose Strategy update mode=inspect and name the exact missing evidence. Cite visual claims with shown observation IDs (e.g., obs 123) or memory references ([mem ...]). Prefix Observed progress, Completion evidence, and any new fact claim with Observed:, Inferred:, or Unknown:. Issue exactly one atomic primitive command for Next VLA instruction without chaining multiple actions. Return the ten labeled fields as plain text.
\end{lstlisting}
  \end{minipage}\hfill
  \begin{minipage}[t]{0.488\textwidth}
    \vspace{0pt}
    {\footnotesize\textbf{(b) Ten-Field Structured Output Format}}
\begin{lstlisting}[basicstyle=\ttfamily\fontsize{6.8pt}{7.9pt}\selectfont,aboveskip=2pt,belowskip=2pt,framesep=3.5pt]
Current goal: <active subgoal description>

Observed progress: <Observed | Inferred | Unknown>:
  <cumulative summary with source citations>

Completion evidence: <cited evidence or None established.>

Task facts update: <Observed/Inferred/Unknown fact at obs ID,
  Correct/Contradict fact_ID, or No new cross-subgoal facts.>

Goal transition: initialize | continue | adjust |
  complete and switch | abandon/correct and switch

Next goal: <next subgoal when switching, or None>

Next VLA instruction: <single atomic primitive | KEEP_CURRENT>

Attempt assessment: attempt=att_####,
  result=progress|no_progress|contradicted|unknown,
  evidence=<obs N or Unknown>, note=<observed change>

Strategy update: mode=start|continue|inspect|adjust,
  change=<method or missing historical evidence>,
  expected_effect=<observable result>, reason=<rationale>

Execution control: execute | continue
\end{lstlisting}
  \end{minipage}
  \caption{\textbf{VLM Planner ($\pi_{\text{plan}}$) prompt and output format.} \textbf{(a)} System prompt governing grounded perception, epistemic tagging, and atomic primitive generation. \textbf{(b)} Ten-field plain-text output format validated prior to committing $\mathcal{M}_{t+1}^{\text{work}}$ and $z_t$.}
  \label{fig:supp_planner_prompt}
\end{figure*}

\begin{figure*}[p]
  \centering
  \begin{minipage}[t]{0.488\textwidth}
    \vspace{0pt}
    {\footnotesize\textbf{(a) Memory Writer System Prompt}}
\begin{lstlisting}[basicstyle=\ttfamily\fontsize{6.8pt}{7.9pt}\selectfont,aboveskip=2pt,belowskip=2pt,framesep=3.5pt]
You index a robot's observed episode. Describe only visible evidence and supplied robot state/action context. The task and commanded_intent are intent, never evidence of completion. Return JSON only:
{"segments": [{"start_obs": int, "end_obs": int,
  "continues_previous": bool, "is_open": bool,
  "summary": str, "objects": [str], "actions": [str],
  "state_changes": [str], "outcome": str,
  "keyframes": [{"obs_id": int, "camera": str,
  "reason": str}]}]}

Segments form an ordered, gapless partition of [publish_start, publish_end). Boundaries use supplied legal boundaries. Keyframes use supplied ids/cameras inside their segment. Actions are visually observed descriptions, not inferred successes from commands. Mark uncertain outcomes unknown.

Only the first segment may continues_previous. Use the supplied active event summary plus visible overlap to decide continuity and summarize the continued event. Only the last segment may is_open. Continue the event as open unless visible evidence supports its ending. Do not report results visible only after publish_end as facts already completed in the prefix.
\end{lstlisting}
  \end{minipage}\hfill
  \begin{minipage}[t]{0.488\textwidth}
    \vspace{0pt}
    {\footnotesize\textbf{(b) Example JSON Payload: Memory Writer Output}}
\begin{lstlisting}[basicstyle=\ttfamily\fontsize{6.8pt}{7.9pt}\selectfont,aboveskip=2pt,belowskip=2pt,framesep=3.5pt]
{
  "segments": [
    {
      "start_obs": 0,
      "end_obs": 140,
      "continues_previous": false,
      "is_open": true,
      "summary": "The gripper approaches the target object; outcome not yet established.",
      "objects": ["object", "gripper"],
      "actions": ["approaching"],
      "state_changes": [],
      "outcome": "unknown",
      "keyframes": [
        {
          "obs_id": 0,
          "camera": "agentview_image",
          "reason": "Initial visible scene arrangement"
        }
      ]
    }
  ]
}
\end{lstlisting}
  \end{minipage}
  \caption{\textbf{Memory Writer prompt and example output payload.} \textbf{(a)} System prompt for sliding-window event segmentation and L1/L2 indexing. \textbf{(b)} Example JSON payload returned by the writer for a single consolidation window.}
  \label{fig:supp_writer_prompt}
\end{figure*}

\begin{figure*}[t]
  \centering
  \begin{minipage}[t]{0.488\textwidth}
    \vspace{0pt}
    {\footnotesize\textbf{(a) Example JSON Payload: Working Memory ($\mathcal{M}_t^{\text{work}}$)}}
\begin{lstlisting}[basicstyle=\ttfamily\fontsize{6.8pt}{7.9pt}\selectfont,aboveskip=2pt,belowskip=2pt,framesep=3.5pt]
{
  "revision": 1,
  "subgoal_id": "sg_001",
  "current_goal": "Inspect the target receptacle",
  "progress": "Observed: Drawer opened at obs 120.",
  "executed_step_count": 50,
  "completion_evidence": "None established.",
  "last_completed_goal": "None.",
  "facts": [
    {
      "id": "fact_001",
      "claim": "Target object visible at obs 120",
      "source": "obs 120",
      "source_obs_ids": [120],
      "source_memory_refs": ["mem:event_01:rev1:L2"],
      "status": "confirmed",
      "evidence_type": "observed"
    }
  ],
  "recent_transition": "continue",
  "active_attempt_id": "att_0001",
  "active_strategy": "Open and inspect drawer",
  "consecutive_no_progress_steps": 0,
  "attempt_summary": "Executed 50 control steps."
}
\end{lstlisting}
  \end{minipage}\hfill
  \begin{minipage}[t]{0.488\textwidth}
    \vspace{0pt}
    {\footnotesize\textbf{(b) Example JSON Payload: Evidence Packet ($\mathcal{E}_t$)}}
\begin{lstlisting}[basicstyle=\ttfamily\fontsize{6.8pt}{7.9pt}\selectfont,aboveskip=2pt,belowskip=2pt,framesep=3.5pt]
{
  "packet_id": "packet_turn_t",
  "episode_id": "ep_001",
  "snapshot_id": 2,
  "input_cutoff_obs": 161,
  "phase": "packet_ready",
  "texts": [
    {
      "source": {
        "kind": "memory_text",
        "source_id": "mem:event_01:rev1:L1",
        "event_id": "event_01",
        "revision": 1,
        "level": "L1"
      },
      "text": "Summary: Gripper opened the drawer."
    }
  ],
  "visual_sources": [
    {
      "kind": "image",
      "obs_id": 120,
      "camera": "agentview_image",
      "transform": "l2_keyframe_256_lanczos",
      "event_id": "event_01",
      "level": "L2"
    }
  ],
  "visual_timepoints": 1,
  "visual_images": 2,
  "conflicts": [],
  "uncovered": [],
  "stop_reason": "L2 evidence judged sufficient"
}
\end{lstlisting}
  \end{minipage}
  \caption{\textbf{Example JSON payloads for Working Memory and Evidence Packet.} \textbf{(a)} Persistent symbolic state ($\mathcal{M}_t^{\text{work}}$) tracking subgoals, epistemic progress, grounded facts, and execution feedback. \textbf{(b)} Compact Evidence Packet ($\mathcal{E}_t$) assembled by $\pi_{\text{drill}}$ under causal cutoff $\tau < N_t$.}
  \label{fig:supp_memory_payloads}
\end{figure*}

\begin{figure*}[t]
  \centering
  \begin{minipage}[t]{0.488\textwidth}
    \vspace{0pt}
    {\footnotesize\textbf{(a) OmniJev Choice-Query Prompt Templates}}
\begin{lstlisting}[basicstyle=\ttfamily\fontsize{6.8pt}{7.9pt}\selectfont,aboveskip=2pt,belowskip=2pt,framesep=3.5pt]
[Shared Sufficiency Criteria]
- sufficient: "Every requested historical fact or explicitly named phase is established by the shown evidence."
- insufficient: "At least one requested historical fact or explicitly named phase is not established."

[1. NEED_GATE]
Decide whether prior event evidence is required before the planner writes its next instruction.
Requested fact: {current_goal}
Required when the request names an earlier state, count, order, comparison, or unresolved conflict. Unnecessary when current images and working memory suffice for the immediate action.
Options: need_history | no_history

[2. ENTRY]
You are the history-injection gate before the planner acts. Candidate summaries are visible only to you.
Requested fact: {current_goal}
Choose event_N if the event covers the missing object or step, reuse_cache / continue_cache for cached evidence, no_inject if current views and working memory suffice, or unknown if unobserved.
Options: event_1..k | reuse_cache | continue_cache |
  more_candidates | no_inject | unknown

[3. L1_SUFFICIENCY & L1_ROUTE]
Requested fact: {current_goal}
Does the shown L1 summary establish that exact fact? Choose sufficient when text resolves it, or insufficient when a phase is missing or visual verification is needed.
L1_ROUTE: same_event_detail (open L2) | unread_candidate | not_found

[4. L2_SUFFICIENCY & L2_ROUTE]
Requested fact: {current_goal}
Does the shown L2 text and keyframes establish that fact? Choose insufficient when temporal order or a visual transition remains unproven.
L2_ROUTE: same_event_detail (open L3) | unread_candidate | not_found

[5. L3_SLICE, L3_SUFFICIENCY & L3_ROUTE]
L3_SLICE: Choose one finite time slice most likely to resolve the ambiguity (slice_1..m).
L3_SUFFICIENCY: Does the shown finite L3 interval establish the requested temporal or visual fact?
L3_ROUTE: densify | next_slice | add_event | stop_insufficient
\end{lstlisting}
  \end{minipage}\hfill
  \begin{minipage}[t]{0.488\textwidth}
    \vspace{0pt}
    {\footnotesize\textbf{(b) Example JSON Payload: Memory Driller Request \& Response}}
\begin{lstlisting}[basicstyle=\ttfamily\fontsize{6.8pt}{7.9pt}\selectfont,aboveskip=2pt,belowskip=2pt,framesep=3.5pt]
// Example Input Request Payload to OmniJev
{
  "state": {
    "images": ["<ordered multi-image panel>"],
    "context_text": "[task] ...\n[current_goal] ...\n[working_memory] ...\n[loaded_evidence] ...\n[image_order] ..."
  },
  "questions": {
    "l2_sufficiency": {
      "type": "choice",
      "instructions": "<context_text>\n---\n<L2 prompt>",
      "criteria": {
        "sufficient": "Every requested historical fact is established by the shown evidence.",
        "insufficient": "At least one requested historical fact is not established."
      }
    }
  }
}

// Example Normalized Output Payload from OmniJev
{
  "answers": {
    "l2_sufficiency": {
      "question_id": "l2_sufficiency",
      "type": "choice",
      "choice": "insufficient",
      "probabilities": {
        "sufficient": 0.20,
        "insufficient": 0.80
      },
      "confidence": 0.80
    }
  },
  "raw_answers": {
    "l2_sufficiency": {
      "choice": "insufficient",
      "abstain": 0.0
    }
  },
  "model": "OmniJev-4B"
}
\end{lstlisting}
  \end{minipage}
  \caption{\textbf{Memory Driller ($\pi_{\text{drill}}$) prompt templates and example JSON payloads.} \textbf{(a)} Choice-query prompts governing entry gating, L1--L3 sufficiency checks, and routing. \textbf{(b)} Example input request and normalized single-pass probability output payload for OmniJev-4B.}
  \label{fig:supp_driller_prompt}
\end{figure*}

% =========================================================================
% Appendix B: Detailed Experimental Protocols
% =========================================================================
\section{Detailed Experimental Protocols}
\label{sec:supp_protocols}

This section details the evaluation benchmarks and simulation environments (\cref{sec:supp_benchmarks}), model checkpoints and system hyperparameters (\cref{sec:supp_hyperparams_sec}), and controlled baseline implementations (\cref{sec:supp_baselines}).

% -------------------------------------------------------------------------
% B.1 Benchmarks and Simulators
% -------------------------------------------------------------------------
\subsection{Benchmarks and Simulators}
\label{sec:supp_benchmarks}

\noindent\textbf{RoboMemArena.}
RoboMemArena~\cite{predimem2026} is a tabletop robotic manipulation benchmark built on the MuJoCo physics simulator and the LIBERO/robosuite framework~\cite{libero2023}, employing a 7-DoF Franka Emika Panda arm with a parallel-jaw gripper and dual RGB cameras (third-person \texttt{agentview} and wrist-mounted \texttt{eye\_in\_hand} at $256\times 256$ resolution).
It comprises 26 long-horizon tasks grouped into four memory-intensive suites: \textit{Multi-Object Transferring} (4 tasks), \textit{Multi-Object Occlusion} (11 tasks), \textit{Multi-Object Counting} (7 tasks), and \textit{Multi-Object Sequence} (4 tasks). Across the benchmark, trajectories average over $1000$ control steps and $5.81$ subtasks per task, with $68.9\%$ ($104/151$) of subtasks requiring historical evidence that is unobservable from the current frame. \cref{tab:supp_robomemarena_tasks} lists all 26 tasks, memory types, benchmark step counts, and task instructions.

\begin{table*}[p]
  \centering
  \footnotesize
  \renewcommand{\arraystretch}{1.08}
  \setlength{\tabcolsep}{4pt}
  \caption{\textbf{Task specifications of the RoboMemArena benchmark.} Adapted from Table~S2 of Lei~\etal~\cite{predimem2026}; \textbf{ID} denotes the official benchmark task identifier (\texttt{Task~1}--\texttt{26}) and average step counts (\textbf{Avg.\ \#Steps}) are reported from the original benchmark. Memory types denote Transferring (T), Occlusion (O), Counting (C), and Sequence (S).}
  \label{tab:supp_robomemarena_tasks}
  \begin{tabular}{ c >{\raggedright\arraybackslash}p{0.30\textwidth} c c >{\raggedright\arraybackslash}p{0.40\textwidth} }
    \toprule
    \textbf{ID} & \textbf{Task Name} & \textbf{Memory Type} & \textbf{Avg.\ \#Steps} & \textbf{Brief Description / Instruction} \\
    \midrule
    \rowcolor{black!5}
    \multicolumn{5}{l}{\textit{Task Suite: Multi-Object Transferring (4 Tasks)}} \\
    18 & Transfer Chocolate Butter & T & 866 & Pick and place chocolate and butter from plate1 to plate2, respectively. \\
    19 & Transfer Sauce Milk Juice & T & 1265 & Pick and place tomato sauce, milk, and orange juice from cabinet1 to cabinet2. \\
    25 & Transfer Butter Cheese & T & 779 & Pick and place butter and cheese from plate1 to plate2, respectively. \\
    26 & Transfer Popcorn Cookies & T & 779 & Pick and place popcorn and cookies from plate1 to plate2, respectively. \\
    \midrule
    \rowcolor{black!5}
    \multicolumn{5}{l}{\textit{Task Suite: Multi-Object Occlusion (11 Tasks)}} \\
    4 & Put Butter in Not-Empty Drawer & O & 1020 & Open all drawers in order. Put butter into the drawer that already contains an object. \\
    5 & Put Butter in Empty Drawer & O & 1806 & Open all drawers in order. Put butter into the empty drawer. \\
    11 & Put Cookies Butter into Drawer Respectively & O + C & 1835 & Open all drawers in order. Put cookies into the top drawer and put butter into another drawer. \\
    12 & Put Cookies Chocolate into Middle Drawer & O & 1370 & Open all drawers in order. Put cookies into the middle drawer and then put chocolate into the same drawer. \\
    13 & Put Butter Cookies into Middle Drawer & O & 1377 & Open all drawers in order. Put butter into the middle drawer and then put cookies into the same drawer. \\
    14 & Put Cookies Chocolate into Drawer Respectively & O & 1832 & Open all drawers in order. Put cookies into the top drawer and put chocolate into another drawer. \\
    17 & Put Butter Chocolate into Middle Drawer & O & 1502 & Open all drawers in order. Put butter into the middle drawer and then put chocolate into the same drawer. \\
    20 & Put Cookies Chocolate into Microwave & O & 1195 & Put cookies into the microwave and then put chocolate into the location where the cookies were placed. \\
    21 & Put Butter Chocolate into Microwave & O & 1175 & Put butter into the microwave and then put chocolate into the location where the butter was placed. \\
    23 & Put Cream Popcorn into Microwave & O & 1175 & Put cream into the microwave and then put popcorn into the location where the cream was placed. \\
    24 & Put Cookies Popcorn into Microwave & O & 1195 & Put cookies into the microwave and then put popcorn into the location where the cookies were placed. \\
    \midrule
    \rowcolor{black!5}
    \multicolumn{5}{l}{\textit{Task Suite: Multi-Object Counting (7 Tasks)}} \\
    6 & Pour Sauce on Cookies $\times 2$ Place Sauce into Drainer & C + O & 624 & Pour tomato sauce over cookies twice and place the sauce bottle into the bowl drainer. \\
    7 & Pour Sauce on Frypan $\times 2$ Place Sauce into Drainer & C + O & 537 & Pour tomato sauce over the frypan twice and place the sauce bottle into the bowl drainer. \\
    8 & Pour Sauce Twice over Chocolate in Frypan Place Sauce into Drainer & C & 910 & Pick and place chocolate into the frypan, pour tomato sauce over it twice, then place the sauce bottle into the bowl drainer. \\
    9 & Pour Sauce $\times 2$ over Butter in Frypan & C & 958 & Put butter into the frypan and pour sauce over it twice. \\
    10 & Pour Wine into Mug Twice & C & 472 & Pour wine into the mug twice. \\
    15 & Pour Milk Twice over Butter in Frypan & C & 1055 & Pick and place butter into the frypan, then pour milk over it twice. \\
    16 & Pour Milk $\times 2$ over Mug Place Milk into Drainer & C + O & 594 & Pick milk from the table, pour it into the mug twice, then place the milk container into the bowl drainer. \\
    \midrule
    \rowcolor{black!5}
    \multicolumn{5}{l}{\textit{Task Suite: Multi-Object Sequence (4 Tasks)}} \\
    1 & Put Cookies Sauce into Basket in Order & S & 742 & Pick and place cookies into the basket, then pick and place tomato sauce into the same basket. \\
    2 & Put Butter Popcorn into Basket in Order & S & 708 & Pick and place butter into the basket, then pick and place popcorn into the same basket. \\
    3 & Put Cream Chocolate into Basket in Order & S & 708 & Pick and place cream into the basket, then pick and place chocolate into the same basket. \\
    22 & Pour Sauce $\times 2$ Put Cookies into Microwave & S & 1565 & Pour tomato sauce over cookies twice, then put the cookies into the microwave. \\
    \bottomrule
  \end{tabular}
\end{table*}

\noindent\textbf{LIBERO-Pro-Long.}
LIBERO-PRO~\cite{liberopro2025} extends the MuJoCo-based LIBERO benchmark~\cite{libero2023} with controlled perturbations to evaluate policy robustness beyond training-set memorization.
In this work, we specifically adopt the \textbf{long-horizon subset} of LIBERO-PRO (built upon \texttt{LIBERO-Long} / \texttt{libero\_10} and denoted \textbf{LIBERO-Pro-Long}) to evaluate memory capabilities under distribution shift.
Each base task in \texttt{LIBERO-Long} chains multiple sequential manipulation stages across kitchen, living room, and study scenes (\eg, placing two distinct objects into a basket or caddy, storing an item inside a microwave or drawer and closing it, or turning on a stove before positioning a moka pot). These multi-stage routines introduce cross-stage historical dependencies: the agent must track which prerequisite objects have already been relocated, preserve stage ordering across visual transitions, and verify whether prior container or appliance interactions succeeded when intermediate states become occluded.
As summarized in \cref{tab:supp_liberopro_tasks}, our LIBERO-Pro-Long evaluation applies all five perturbation suites (\texttt{Swap}, \texttt{Object}, \texttt{Task}, \texttt{Env.}, and \texttt{Lan.}) to the 10 base \texttt{libero\_10} tasks across five random seeds (\texttt{seed=0}--\texttt{4}), yielding 50 evaluation cases per seed and 250 rollouts per method under a unified context-window protocol (\cref{tab:main_libero}).

\noindent\textbf{RoboMME.}
RoboMME~\cite{robomme2026} is a standardized benchmark built on the GPU-accelerated ManiSkill3 / SAPIEN simulator with a 7-DoF Franka Emika Panda arm, designed to evaluate generalist manipulation policies across distinct cognitive memory dimensions.
We evaluate on all 16 tasks of RoboMME across its four official suites (4 tasks per suite), as detailed in \cref{tab:supp_robomme_tasks}: \textit{Counting} (temporal memory for tracking repetition counts and stopping conditions), \textit{Permanence} (spatial memory for tracking occluded and swapped objects), \textit{Reference} (object memory for resolving visual, video, and language referential cues), and \textit{Imitation} (procedural memory for reproducing demonstrated motion trajectories). Several RoboMME tasks (such as \texttt{VideoUnmask}, \texttt{VideoRepick}, \texttt{VideoPlaceOrder}, and \texttt{MoveCube}) condition directly on video demonstration prompts rather than text-only instructions.

\begin{table}[t]
  \centering
  \scriptsize
  \renewcommand{\arraystretch}{1.08}
  \setlength{\tabcolsep}{3.5pt}
  \caption{\textbf{Perturbation suites of LIBERO-Pro-Long}~\cite{liberopro2025, libero2023}. All five systematic perturbation categories are applied to the 10 multi-stage tasks of \texttt{LIBERO-Long} (\texttt{libero\_10}), forming 50 evaluation cases per seed.}
  \label{tab:supp_liberopro_tasks}
  \begin{tabular}{l l c >{\raggedright\arraybackslash}p{0.40\columnwidth}}
    \toprule
    \textbf{Category} & \textbf{Subset ID} & \textbf{\#Tasks} & \textbf{Perturbation Description} \\
    \midrule
    Swap & \texttt{libero\_10\_swap} & 10 & Swaps initial object positions and spatial layouts to test spatial generalization across stages. \\
    Object & \texttt{libero\_10\_object} & 10 & Replaces or alters manipulated objects and visual attributes to test object generalization. \\
    Task & \texttt{libero\_10\_task} & 10 & Modifies task objectives, target receptacles, or stage execution logic. \\
    Env. & \texttt{libero\_10\_env} & 10 & Substitutes background workspace environments and scene appearances to test environmental robustness. \\
    Lan. & \texttt{libero\_10\_lan} & 10 & Rephrases natural-language instructions to test linguistic robustness in multi-step planning. \\
    \midrule
    \rowcolor{black!5}
    \textbf{Total} & — & \textbf{50} & Full five-axis long-horizon evaluation across kitchen, living room, and study scenes. \\
    \bottomrule
  \end{tabular}
\end{table}

\begin{table}[t]
  \centering
  \scriptsize
  \renewcommand{\arraystretch}{1.08}
  \setlength{\tabcolsep}{3.5pt}
  \caption{\textbf{Task suites and evaluated scope on RoboMME}~\cite{robomme2026}. The 16 history-dependent tasks span four cognitive memory suites.}
  \label{tab:supp_robomme_tasks}
  \begin{tabular}{l l c >{\raggedright\arraybackslash}p{0.39\columnwidth}}
    \toprule
    \textbf{Suite} & \textbf{Memory Dimension} & \textbf{\#Tasks} & \textbf{Evaluated Tasks \& Memory Demand} \\
    \midrule
    Counting & Temporal (``When'') & 4 & \texttt{BinFill}, \texttt{PickXtimes}, \texttt{SwingXtimes}, \texttt{StopCube}: track repetition counts and temporal stopping conditions. \\
    Permanence & Spatial (``Where'') & 4 & \texttt{VideoUnmask}, \texttt{VideoUnmaskSwap}, \texttt{ButtonUnmask}, \texttt{ButtonUnmaskSwap}: localize targets under occlusion and position swaps. \\
    Reference & Object (``What'') & 4 & \texttt{PickHighlight}, \texttt{VideoRepick}, \texttt{VideoPlaceButton}, \texttt{VideoPlaceOrder}: preserve object identity from earlier visual or video cues. \\
    Imitation & Procedural (``How'') & 4 & \texttt{MoveCube}, \texttt{InsertPeg}, \texttt{PatternLock}, \texttt{RouteStick}: reproduce demonstrated manipulation trajectories. \\
    \midrule
    \rowcolor{black!5}
    \textbf{Total} & — & \textbf{16} & Full benchmark evaluation across all four cognitive memory categories. \\
    \bottomrule
  \end{tabular}
\end{table}

% -------------------------------------------------------------------------
% B.2 Models and Key Parameters
% -------------------------------------------------------------------------
\subsection{Models and Key Parameters}
\label{sec:supp_hyperparams_sec}

\noindent\textbf{Model Identity and Execution Setup.}
All modules in DrillMem operate in a training-free manner at deployment time using fixed pretrained checkpoints:
\begin{itemize}
    \item \textbf{VLM Planner ($\pi_{\text{plan}}$) and Memory Writer:} On RoboMemArena and LIBERO-Pro-Long, we evaluate two high-level VLM backbones: \texttt{GPT-6-luna} and \texttt{gemini-3.8-flash} (with the memory writer sharing the same VLM as $\pi_{\text{plan}}$). On RoboMME, we adopt the benchmark's official fine-tuned \texttt{Qwen3-VL-4B} (\texttt{SimpleSG}) VLM planner~\cite{robomme2026}. Using the official domain-adapted planner isolates the contribution of the memory framework from zero-shot API domain gaps and natively supports RoboMME tasks that condition on video demonstration prompts.
    \item \textbf{Frozen VLA Policy ($\pi_{\text{vla}}$):} All compared memory methods within each benchmark share an identical, parameter-frozen $\pi_{0.5}$~\cite{pi0} low-level executor:
    \begin{itemize}
        \item \textit{RoboMemArena:} Official PrediMem fine-tuned $\pi_{0.5}$ checkpoint (\url{https://huggingface.co/huashuolei/PrediMem/tree/main/vla_alltask}).
        \item \textit{LIBERO-Pro-Long:} Official LIBERO fine-tuned $\pi_{0.5}$ checkpoint (\url{https://huggingface.co/lerobot/pi05_libero_finetuned_v044}).
        \item \textit{RoboMME:} Official \texttt{symbolic-simple-subgoal} $\pi_{0.5}$ policy~\cite{robomme2026}.
    \end{itemize}
    \item \textbf{Memory Driller ($\pi_{\text{drill}}$):} We use the open-source \texttt{OmniJev-4B} (v1.1) decision model~\cite{omnijev2026} (\url{https://huggingface.co/tinnel123/OmniJev}).
\end{itemize}

\begin{table}[t]
  \centering
  \scriptsize
  \renewcommand{\arraystretch}{1.06}
  \setlength{\tabcolsep}{4pt}
  \caption{\textbf{Key mechanism parameters} for progressive retrieval, context budgets, sliding-window consolidation, and closed-loop execution.}
  \label{tab:supp_hyperparams}
  \begin{tabular}{l l}
    \toprule
    \textbf{Parameter} & \textbf{Value} \\
    \midrule
    \rowcolor{black!5}
    \multicolumn{2}{l}{\textit{Retrieval Budget}} \\
    Max retrieval steps ($K_{\text{max}}$) & $3$ (distinct events) \\
    Candidate pool page size (top-$k$) & $5$ events \\
    Max L3 video slices per turn / per event & $3$ / $3$ \\
    Max memory tool reads / driller queries & $16$ / $25$ \\
    \midrule
    \rowcolor{black!5}
    \multicolumn{2}{l}{\textit{Token and Text Budget}} \\
    Max input context window & $256\text{k}$ tokens \\
    Max output generation length & $4096$ tokens \\
    Working Memory ($\mathcal{M}_t^{\text{work}}$) text budget & $4000$ chars \\
    Evidence Packet ($\mathcal{E}_t$) text budget & $4000$ chars \\
    \midrule
    \rowcolor{black!5}
    \multicolumn{2}{l}{\textit{Visual Budget}} \\
    Memory Driller panel capacity & $\le 8$ images \\
    Recent Memory ($\mathcal{M}_t^{\text{rec}}$) base visual budget & $10$ timepoints ($20$ images) \\
    Evidence Packet ($\mathcal{E}_t$) visual budget & $8$ timepoints ($16$ images) \\
    L3 slice sampling (overview / dense) & $4$ / $6$ timepoints \\
    Combined VLM Planner visual cap & $18$ timepoints ($36$ images) \\
    \midrule
    \rowcolor{black!5}
    \multicolumn{2}{l}{\textit{Window and Event Segmentation}} \\
    Observation Buffer window / overlap ($B / O$) & $160 / 20$ steps \\
    Consolidation frontier advance ($B - O$) & $140$ steps \\
    Recent Memory ($\mathcal{M}_t^{\text{rec}}$) range & $[P_t, N_t)$ \\
    Writer input sample / output keyframes & $8$ timepoints / $\le 6$ \\
    \midrule
    \rowcolor{black!5}
    \multicolumn{2}{l}{\textit{Closed-Loop Execution}} \\
    VLM Planner replanning interval ($N$) & $5$ VLA chunks \\
    VLA action horizon ($H$) & $10$ control steps \\
    Max environment steps per turn ($NH$) & $50$ control steps \\
    Gripper early-return tolerance ($\epsilon_{\text{grip}} / h_{\text{hold}}$) & $0.002\,\text{rad}$ / $3$ steps \\
    \bottomrule
  \end{tabular}
\end{table}

\noindent\textbf{Retrieval, Context, and Window Parameters.}
\cref{tab:supp_hyperparams} summarizes the effective mechanism parameters across five groups: retrieval budget, token and text budget, visual budget, sliding-window segmentation, and closed-loop execution.
Each visual timepoint pairs synchronized third-person (\texttt{agentview}) and wrist (\texttt{eye\_in\_hand}) RGB frames at $256\times 256$ resolution. Within the $8$-image panel budget of $\pi_{\text{drill}}$, the latest dual-camera observation always occupies two slots, leaving up to $6$ historical images for sufficiency verification. While generative VLM calls use a $256\text{k}$ input context window and a $4096$-token generation cap, $\pi_{\text{drill}}$ generates $0$ text tokens via single-pass classification heads. For closed-loop execution (capped at $2500$ environment steps per episode), gripper early return compares the two finger-joint positions against target openings $[0.040, -0.040]$ (open) or $[0.0, 0.0]$ (close), and execution stagnation feedback triggers after $50$ cumulative no-progress steps under the same subgoal.

% -------------------------------------------------------------------------
% B.3 Baseline Implementations
% -------------------------------------------------------------------------
\subsection{Baseline Implementations}
\label{sec:supp_baselines}

Within each planner group, all controlled baselines share the exact same VLM Planner backbone ($\pi_{\text{plan}}$), frozen VLA Policy ($\pi_{\text{vla}}$), camera views, and environment seeds, differing only in how historical trajectories are stored and accessed:
\begin{itemize}
    \item \textbf{Full Context:} Directly concatenates the raw video frames returned by the environment and the action records produced in previous turns into the VLM Planner's prompt in chronological order. Once the accumulated trajectory reaches the maximum context capacity supported by the model or API, the oldest historical frames are truncated in a first-in-first-out (FIFO) manner.
    \item \textbf{Direct Search-Tool Retrieval:} Stores the complete episode video archive in long-term memory while maintaining the same Working Memory $\mathcal{M}_t^{\text{work}}$, base visual budget, and $N=5$ chunk execution loop as DrillMem. During planning, $\pi_{\text{plan}}$ emits free-form natural-language queries (\texttt{Search\_Memory(\{"query": ...\})}), which are matched against archived episode frames via cross-modal embedding similarity (\texttt{Qwen3-VL-Embedding-2B}) to retrieve top-$k$ matching keyframes (up to $8$ timepoints / $16$ images per turn).
    \item \textbf{WM Only:} Disables long-term memory retrieval ($\mathcal{E}_t = \emptyset$) while keeping Working Memory $\mathcal{M}_t^{\text{work}}$, Recent Memory $\mathcal{M}_t^{\text{rec}}$, the ten-field decision protocol, and the closed-loop VLA execution schedule identical to DrillMem.
    \item \textbf{DrillMem-Tool:} Shares the exact same online event segmentation writer, L1--L3 Hierarchical Memory Bank $\mathcal{M}_t^{\text{bank}}$, Working Memory $\mathcal{M}_t^{\text{work}}$, visual and text budgets, and closed-loop execution interface as DrillMem. The sole difference is that progressive retrieval is controlled directly by the primary VLM Planner $\pi_{\text{plan}}$ through multi-turn JSON tool calls (\texttt{memory\_search}, \texttt{memory\_load}, \texttt{memory\_drill}, and \texttt{memory\_control}) rather than being offloaded to the lightweight Memory Driller $\pi_{\text{drill}}$.
\end{itemize}

% =========================================================================
% Appendix C: Per-Task Multi-Seed Results on RoboMemArena
% =========================================================================
\section{Per-Task Multi-Seed Results on RoboMemArena}
\label{sec:supp_multiseed}

\cref{tab:supp_robomemarena_pertask} reports the complete per-task breakdown corresponding to the five-seed RoboMemArena summary in \cref{tab:main_robomemarena} (\texttt{seed=100}--\texttt{104}, 26 tasks per seed, 130 rollouts per method per planner; 780 controlled episodes in total). All compared systems share identical environment initializations and the frozen PrediMem $\pi_{0.5}$ executor (\cref{sec:supp_hyperparams_sec}).

At the individual task level, DrillMem's gains concentrate on long-horizon or temporally ambiguous tasks: it improves multi-stage pouring (\texttt{Task~15}, where both baselines score $0.0\%$ TSR under either planner), long-horizon sequencing (\texttt{Task~22}, $>1500$ steps), and microwave/middle-drawer occlusion (\texttt{Task~13}, \texttt{Task~20}, \texttt{Task~24}). Meanwhile, \texttt{Task~4}, \texttt{Task~5}, \texttt{Task~12}, and \texttt{Task~14} remain at $0.0\%$ TSR for all methods and \texttt{Task~11} is solved only by Direct Search-Tool Retrieval under \texttt{gemini-3.8-flash} ($40.0\%$), highlighting the challenge of multi-drawer occlusion.

\begin{table*}[t]
  \centering
  \scriptsize
  \renewcommand{\arraystretch}{1.04}
  \setlength{\tabcolsep}{3.8pt}
  \caption{\textbf{Per-task five-seed results across all 26 RoboMemArena tasks (companion to \cref{tab:main_robomemarena}).} Each entry reports five-seed average \textbf{TSR (\%)} and \textbf{CSR (\%)} over \texttt{seed=100}--\texttt{104} for Full Context (\textbf{Full Ctx.}), Direct Search-Tool Retrieval (\textbf{Dir.\ Search}), and \textbf{DrillMem (Ours)}. Within each planner group, best non-zero TSR and CSR per row are bold.}
  \label{tab:supp_robomemarena_pertask}
  \begin{tabular}{l cc cc cc @{\hspace{12pt}} cc cc cc}
    \toprule
    & \multicolumn{6}{c}{\textbf{Planner: \texttt{GPT-6-luna}}} & \multicolumn{6}{c}{\textbf{Planner: \texttt{gemini-3.8-flash}}} \\
    \cmidrule(lr){2-7} \cmidrule(lr){8-13}
    & \multicolumn{2}{c}{\textbf{Full Ctx.}} & \multicolumn{2}{c}{\textbf{Dir.\ Search}} & \multicolumn{2}{c}{\textbf{DrillMem}} & \multicolumn{2}{c}{\textbf{Full Ctx.}} & \multicolumn{2}{c}{\textbf{Dir.\ Search}} & \multicolumn{2}{c}{\textbf{DrillMem}} \\
    \cmidrule(lr){2-3} \cmidrule(lr){4-5} \cmidrule(lr){6-7} \cmidrule(lr){8-9} \cmidrule(lr){10-11} \cmidrule(lr){12-13}
    \textbf{Task / Suite} & TSR & CSR & TSR & CSR & TSR & CSR & TSR & CSR & TSR & CSR & TSR & CSR \\
    \midrule
    \rowcolor{black!5}
    \multicolumn{13}{l}{\textit{Suite: Multi-Object Transferring (4 Tasks)}} \\
    \texttt{Task~18} & 60.0 & 70.0 & \textbf{80.0} & \textbf{85.0} & \textbf{80.0} & 80.0 & 40.0 & 50.0 & 40.0 & 50.0 & \textbf{80.0} & \textbf{90.0} \\
    \texttt{Task~19} & 0.0 & 26.7 & 0.0 & \textbf{33.3} & \textbf{20.0} & \textbf{33.3} & 20.0 & 40.0 & \textbf{40.0} & \textbf{66.7} & \textbf{40.0} & \textbf{66.7} \\
    \texttt{Task~25} & 80.0 & 90.0 & 60.0 & 80.0 & \textbf{100.0} & \textbf{100.0} & 80.0 & 90.0 & \textbf{100.0} & \textbf{100.0} & \textbf{100.0} & \textbf{100.0} \\
    \texttt{Task~26} & 60.0 & 80.0 & 60.0 & 80.0 & \textbf{80.0} & \textbf{90.0} & \textbf{60.0} & \textbf{80.0} & \textbf{60.0} & 70.0 & 40.0 & 63.3 \\
    \rowcolor{black!3}
    \textit{Suite Avg.} & 50.0 & 66.7 & 50.0 & 69.6 & \textbf{70.0} & \textbf{75.8} & 50.0 & 65.0 & 60.0 & 71.7 & \textbf{65.0} & \textbf{80.0} \\
    \midrule
    \rowcolor{black!5}
    \multicolumn{13}{l}{\textit{Suite: Multi-Object Occlusion (11 Tasks)}} \\
    \texttt{Task~4} & 0.0 & 0.0 & 0.0 & 0.0 & 0.0 & \textbf{5.0} & 0.0 & \textbf{20.0} & 0.0 & 12.5 & 0.0 & 5.0 \\
    \texttt{Task~5} & 0.0 & 0.0 & 0.0 & \textbf{2.5} & 0.0 & 0.0 & 0.0 & 0.0 & 0.0 & \textbf{5.0} & 0.0 & \textbf{5.0} \\
    \texttt{Task~11} & 0.0 & \textbf{48.0} & 0.0 & 32.0 & 0.0 & \textbf{48.0} & 0.0 & 32.0 & \textbf{40.0} & \textbf{72.0} & 0.0 & 36.0 \\
    \texttt{Task~12} & 0.0 & 33.3 & 0.0 & 26.7 & 0.0 & \textbf{53.3} & 0.0 & 33.3 & 0.0 & 33.3 & 0.0 & \textbf{40.0} \\
    \texttt{Task~13} & 0.0 & 60.0 & 0.0 & 33.3 & \textbf{40.0} & \textbf{80.0} & 0.0 & 53.3 & \textbf{40.0} & 66.7 & \textbf{40.0} & \textbf{80.0} \\
    \texttt{Task~14} & 0.0 & 16.0 & 0.0 & \textbf{24.0} & 0.0 & 20.0 & 0.0 & \textbf{48.0} & 0.0 & 32.0 & 0.0 & 24.0 \\
    \texttt{Task~17} & 0.0 & 20.0 & \textbf{20.0} & 40.0 & 0.0 & \textbf{46.7} & 0.0 & 20.0 & 0.0 & \textbf{53.3} & 0.0 & 40.0 \\
    \texttt{Task~20} & 20.0 & 46.7 & 40.0 & 60.0 & \textbf{60.0} & \textbf{73.3} & 0.0 & 20.0 & 20.0 & 60.0 & \textbf{60.0} & \textbf{66.7} \\
    \texttt{Task~21} & \textbf{80.0} & \textbf{80.0} & 60.0 & \textbf{80.0} & 60.0 & \textbf{80.0} & 60.0 & 80.0 & \textbf{100.0} & \textbf{100.0} & 80.0 & 93.3 \\
    \texttt{Task~23} & 80.0 & 93.3 & \textbf{100.0} & \textbf{100.0} & 60.0 & 80.0 & \textbf{100.0} & \textbf{100.0} & 80.0 & 93.3 & 80.0 & 93.3 \\
    \texttt{Task~24} & 20.0 & 46.7 & 40.0 & 60.0 & \textbf{60.0} & \textbf{73.3} & 20.0 & 26.7 & 20.0 & 53.3 & \textbf{60.0} & \textbf{73.3} \\
    \rowcolor{black!3}
    \textit{Suite Avg.} & 18.2 & 40.4 & 23.6 & 41.7 & \textbf{25.5} & \textbf{50.9} & 16.4 & 39.4 & 27.3 & \textbf{52.9} & \textbf{29.1} & 50.6 \\
    \midrule
    \rowcolor{black!5}
    \multicolumn{13}{l}{\textit{Suite: Multi-Object Counting (7 Tasks)}} \\
    \texttt{Task~6} & 0.0 & 40.0 & \textbf{40.0} & \textbf{66.7} & 0.0 & 46.7 & \textbf{20.0} & \textbf{53.3} & 0.0 & 13.3 & \textbf{20.0} & \textbf{53.3} \\
    \texttt{Task~7} & 0.0 & 60.0 & \textbf{40.0} & \textbf{80.0} & \textbf{40.0} & \textbf{80.0} & 60.0 & 73.3 & \textbf{80.0} & \textbf{93.3} & 60.0 & 73.3 \\
    \texttt{Task~8} & \textbf{20.0} & 33.3 & \textbf{20.0} & \textbf{60.0} & \textbf{20.0} & \textbf{60.0} & 0.0 & 26.7 & 0.0 & 53.3 & \textbf{40.0} & \textbf{73.3} \\
    \texttt{Task~9} & \textbf{40.0} & \textbf{80.0} & 0.0 & 60.0 & 20.0 & 60.0 & \textbf{40.0} & \textbf{80.0} & \textbf{40.0} & \textbf{80.0} & \textbf{40.0} & \textbf{80.0} \\
    \texttt{Task~10} & 80.0 & 93.3 & 80.0 & 93.3 & \textbf{100.0} & \textbf{100.0} & \textbf{80.0} & \textbf{93.3} & 40.0 & 80.0 & \textbf{80.0} & 86.7 \\
    \texttt{Task~15} & 0.0 & 26.7 & 0.0 & 20.0 & \textbf{60.0} & \textbf{73.3} & 0.0 & 13.3 & 0.0 & 26.7 & \textbf{40.0} & \textbf{46.7} \\
    \texttt{Task~16} & 0.0 & 66.7 & \textbf{20.0} & \textbf{73.3} & \textbf{20.0} & 60.0 & \textbf{20.0} & \textbf{73.3} & \textbf{20.0} & \textbf{73.3} & 0.0 & 66.7 \\
    \rowcolor{black!3}
    \textit{Suite Avg.} & 20.0 & 57.1 & 28.6 & 64.8 & \textbf{37.1} & \textbf{68.6} & 31.4 & 59.0 & 25.7 & 60.0 & \textbf{40.0} & \textbf{68.6} \\
    \midrule
    \rowcolor{black!5}
    \multicolumn{13}{l}{\textit{Suite: Multi-Object Sequence (4 Tasks)}} \\
    \texttt{Task~1} & \textbf{60.0} & \textbf{70.0} & \textbf{60.0} & \textbf{70.0} & \textbf{60.0} & \textbf{70.0} & \textbf{80.0} & 80.0 & 60.0 & 80.0 & \textbf{80.0} & \textbf{90.0} \\
    \texttt{Task~2} & \textbf{100.0} & \textbf{100.0} & \textbf{100.0} & \textbf{100.0} & \textbf{100.0} & \textbf{100.0} & \textbf{100.0} & \textbf{100.0} & \textbf{100.0} & \textbf{100.0} & 80.0 & 90.0 \\
    \texttt{Task~3} & \textbf{100.0} & \textbf{100.0} & \textbf{100.0} & \textbf{100.0} & \textbf{100.0} & \textbf{100.0} & \textbf{100.0} & \textbf{100.0} & \textbf{100.0} & \textbf{100.0} & \textbf{100.0} & \textbf{100.0} \\
    \texttt{Task~22} & 80.0 & 86.7 & 60.0 & 66.7 & \textbf{100.0} & \textbf{100.0} & \textbf{60.0} & 73.3 & \textbf{60.0} & 73.3 & \textbf{60.0} & \textbf{86.7} \\
    \rowcolor{black!3}
    \textit{Suite Avg.} & 85.0 & 89.2 & 80.0 & 84.2 & \textbf{90.0} & \textbf{92.5} & \textbf{85.0} & 88.3 & 80.0 & 88.3 & 80.0 & \textbf{91.7} \\
    \midrule
    \rowcolor{accentblue!10}
    \textbf{Overall Avg.} & 33.8 & 56.4 & 37.7 & 58.7 & \textbf{45.4} & \textbf{65.9} & 36.2 & 56.2 & 40.0 & 63.1 & \textbf{45.4} & \textbf{66.3} \\
    \bottomrule
  \end{tabular}
\end{table*}

% =========================================================================
% Appendix D: Detailed Qualitative Case Studies
% =========================================================================
\section{Detailed Qualitative Case Studies}
\label{sec:supp_case_studies}

To complement the quantitative benchmarks and illustrate how historical evidence shapes closed-loop planning decisions, this section presents detailed trajectory analyses on RoboMemArena across three mechanistic categories:
(i)~\textbf{Baseline Failure: History Loss} (\cref{sec:supp_d1_history_loss}),
(ii)~\textbf{Baseline Failure: Granularity Mismatch} (\cref{sec:supp_d2_granularity}), and
(iii)~\textbf{DrillMem Success} (\cref{sec:supp_d3_success}).
As summarized in \cref{tab:supp_qual_overview}, we examine eight selected rollouts spanning six tasks (\texttt{Task~7}, \texttt{Task~8}, \texttt{Task~10}, \texttt{Task~12}, \texttt{Task~15}, and \texttt{Task~22}). Cases are selected to span complementary historical dependencies (event counting, cross-stage ordering, occluded state transitions, and grasp disambiguation) with complete logged retrieval traces and visual inputs, while sharing \texttt{Task~7} across all three subsections to contrast how each memory paradigm handles the same two-pour counting and container-transfer dependency.
For every case, we trace the sequence of observations, retrieval decisions, and execution outcomes across \textit{Task Goal \& Historical Dependency}, \textit{Observed Context \& Retrieval/Decision Trace}, and \textit{Subsequent Execution \& Outcome}. All visual frames are exported directly from the model input arrays and frozen memory index snapshots recorded during execution.

\begin{table*}[t]
  \centering
  \scriptsize
  \renewcommand{\arraystretch}{1.10}
  \setlength{\tabcolsep}{4.5pt}
  \caption{\textbf{Overview of qualitative case studies on RoboMemArena across Appendices~D.1--D.3.} \texttt{Task~7} is analyzed across all three memory paradigms to contrast history loss, flat keyframe granularity mismatch, and progressive L1--L3 temporal verification. Stage scores denote single-episode subtask completion percentages.}
  \label{tab:supp_qual_overview}
  \begin{tabular}{l c l >{\raggedright\arraybackslash}p{0.26\textwidth} >{\raggedright\arraybackslash}p{0.33\textwidth} c}
    \toprule
    \textbf{Case ID} & \textbf{Task} & \textbf{Method} & \textbf{Required Historical Fact} & \textbf{Memory / Retrieval Behavior} & \textbf{Stage Score} \\
    \midrule
    \rowcolor{black!5}
    \multicolumn{6}{l}{\textit{D.1 Baseline Failure: History Loss (\cref{sec:supp_d1_history_loss})}} \\
    D.1-A & 7 & Full Context & Whether the first sauce pour over the frypan has already been completed. & First pour exits the context window; pour count remains \texttt{Unknown} at steps 1200/2100. & 66.7\% \\
    D.1-B & 22 & Full Context & Whether two prerequisite sauce pours over cookies are complete before microwave stage. & Without persistent stage state, planner jumps to cookies/microwave (steps 600/900) and regresses to sauce (step 1200). & 33.3\% \\
    \midrule
    \rowcolor{black!5}
    \multicolumn{6}{l}{\textit{D.2 Baseline Failure: Granularity Mismatch (\cref{sec:supp_d2_granularity})}} \\
    D.2-A & 12 & Direct Search-Tool & Temporal transition confirming middle drawer closure and gripper separation. & Queries closed-drawer state at step 1500 but retrieves 8 early opening-phase frames (\texttt{obs~240--330}), missing \texttt{obs~700--760}. & 33.3\% \\
    D.2-B & 15 & Direct Search-Tool & Whether the milk carton was already lifted and tilted over the frypan. & Queries pickup history at step 1150 after lift ($t=938$) but retrieves only pre-lift frames (\texttt{obs~430--781}), missing \texttt{obs~930--970}. & 33.3\% \\
    D.2-C & 7 & Direct Search-Tool & Sequential completion of two consecutive sauce pours into the frypan. & Returns 8 disjoint keyframes (\texttt{obs~221--300} and \texttt{1111--1151}) with an 810-step gap; 4 follow-up queries return \texttt{NO\_MATCH}. & 66.7\% \\
    \midrule
    \rowcolor{black!5}
    \multicolumn{6}{l}{\textit{D.3 DrillMem Success (\cref{sec:supp_d3_success})}} \\
    \rowcolor{accentblue!10}
    D.3-A & 8 & \textbf{DrillMem} & Whether chocolate has already been placed into the frypan before pouring sauce. & Placement fact (\texttt{obs~410}) persists in Working Memory $\mathcal{M}_t^{\text{work}}$ at step 650; \texttt{need\_gate} halts retrieval with 0 LTM images. & \textbf{100.0\%} \\
    \rowcolor{accentblue!10}
    D.3-B & 10 & \textbf{DrillMem} & Disambiguating prior stationary open-gripper attempts from a closed bottle grasp. & Drills from L1 (\texttt{outcome: unknown}) to L2 keyframes (\texttt{obs~97--420}); combines with \texttt{obs~760} to confirm grasp and lift. & \textbf{100.0\%} \\
    \rowcolor{accentblue!10}
    D.3-C & 7 & \textbf{DrillMem} & Verifying the temporal order and completion of two consecutive sauce pours. & Drills $\text{L1}\to\text{L2}\to\text{L3}$ temporal slices (\texttt{obs~807--817} and \texttt{1210--1220}) to verify both pours in sequence and advance to drainer placement. & \textbf{100.0\%} \\
    \bottomrule
  \end{tabular}
\end{table*}

% -------------------------------------------------------------------------
% D.1 Baseline Failure: History Loss
% -------------------------------------------------------------------------
\subsection{Baseline Failure: History Loss}
\label{sec:supp_d1_history_loss}

\begin{figure*}[t]
  \centering
  \footnotesize
  \textbf{(a) Case D.1-A: Task 7 (\texttt{Full Context}): Earlier First Pour Exits Recent Window (Stage Score: 66.7\%)}\\[3pt]
  \begin{minipage}[t]{0.24\textwidth}
    \centering
    \suppframe{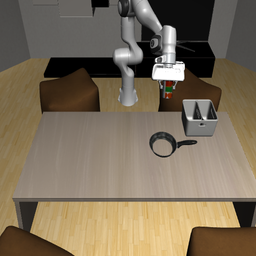}\\[2pt]
    {\scriptsize \textbf{Step 800 (\texttt{obs 810}, agentview)}\\Bottle lifted above frypan; first pour (\texttt{02\_Pour\_One}) completes at $t=816$.}
  \end{minipage}\hfill
  \begin{minipage}[t]{0.24\textwidth}
    \centering
    \suppframe{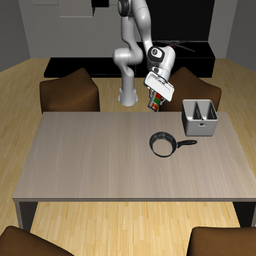}\\[2pt]
    {\scriptsize \textbf{Step 1200 (\texttt{obs 1210}, agentview)}\\Earlier pour dropped by FIFO truncation; planner marks pour count \texttt{Unknown}.}
  \end{minipage}\hfill
  \begin{minipage}[t]{0.24\textwidth}
    \centering
    \suppframe{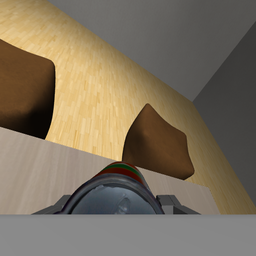}\\[2pt]
    {\scriptsize \textbf{Step 1200 (\texttt{obs 1210}, wrist)}\\No pouring motion visible in recent window; repeats approach to frypan.}
  \end{minipage}\hfill
  \begin{minipage}[t]{0.24\textwidth}
    \centering
    \suppframe{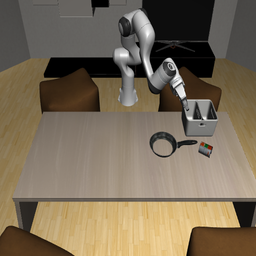}\\[2pt]
    {\scriptsize \textbf{Step 2100 (\texttt{obs 2110}, agentview)}\\First/second pour still \texttt{Unknown}; stalls without completing second pour.}
  \end{minipage}

  \vspace{6pt}
  \textbf{(b) Case D.1-B: Task 22 (\texttt{Full Context}): Cross-Stage Goal Oscillation (Stage Score: 33.3\%)}\\[3pt]
  \begin{minipage}[t]{0.24\textwidth}
    \centering
    \suppframe{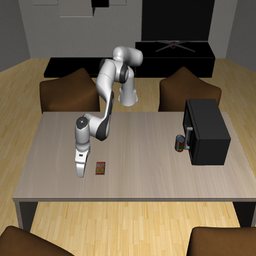}\\[2pt]
    {\scriptsize \textbf{Step 600 (\texttt{obs 610}, agentview)}\\Before completing sauce pours, goal prematurely jumps to \texttt{Grasp cookie box}.}
  \end{minipage}\hfill
  \begin{minipage}[t]{0.24\textwidth}
    \centering
    \suppframe{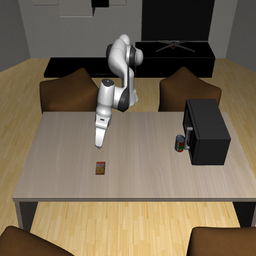}\\[2pt]
    {\scriptsize \textbf{Step 900 (\texttt{obs 910}, agentview)}\\Continues downstream stage jump to \texttt{Open the microwave} handle.}
  \end{minipage}\hfill
  \begin{minipage}[t]{0.24\textwidth}
    \centering
    \suppframe{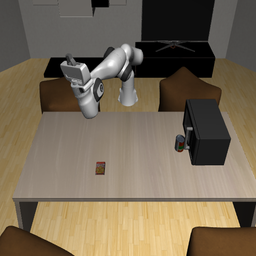}\\[2pt]
    {\scriptsize \textbf{Step 1200 (\texttt{obs 1210}, agentview)}\\Pour status \texttt{Unknown}; regresses back to \texttt{Grasp tomato sauce bottle}.}
  \end{minipage}\hfill
  \begin{minipage}[t]{0.24\textwidth}
    \centering
    \suppframe{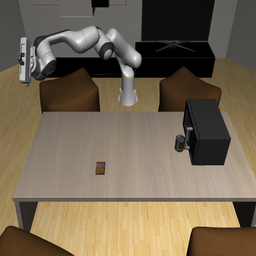}\\[2pt]
    {\scriptsize \textbf{Step 2400 (\texttt{obs 2410}, agentview)}\\Prior pour progress remains unverified; episode ends with only lift completed.}
  \end{minipage}
  \caption{\textbf{Qualitative trajectories of baseline history loss (\cref{sec:supp_d1_history_loss}).} Actual model input frames exported from independent episodes; text summarizes logged planner decisions. \textbf{(a)} In \texttt{Task~7}, once the first pour ($t=816$) leaves the recent observation window, the planner cannot determine the completed pour count at steps 1200 and 2100. \textbf{(b)} In \texttt{Task~22}, lacking persistent stage tracking, the planner oscillates between downstream cookie/microwave goals (steps 600 and 900) and upstream sauce-bottle grasping (steps 1200 and 2400).}
  \label{fig:supp_d1_history_loss}
\end{figure*}

When long-term episodic retrieval and persistent working memory are absent and earlier history is dropped by FIFO context-window truncation, the VLM Planner must infer multi-stage progress solely from its retained recent observation window. Once a completed interaction exits this truncated horizon, the planner suffers from an information discontinuity that manifests in two characteristic failure patterns (\cref{fig:supp_d1_history_loss}): losing track of completed repetition counts (\textbf{Case~D.1-A}) and oscillating across incompatible task stages (\textbf{Case~D.1-B}).

\noindent\textbf{Case D.1-A: Unresolved Pour Count after Milestone Exit (\texttt{Task~7}, \texttt{Full Context}).}
\begin{itemize}
    \item \textit{Task Goal \& Historical Dependency:} \texttt{Task~7} requires picking up the tomato sauce bottle, pouring it over the frypan twice consecutively, and placing the bottle into the bowl drainer. At any point after lifting the bottle, the planner's next subtask depends on knowing whether the first and second pours have already occurred.
    \item \textit{Observed Context \& Decision Trace:} During execution (\cref{fig:supp_d1_history_loss}a), the environment registers bottle pickup (\texttt{01\_Lift\_Tomato\_Sauce}) at $t=733$ and the first pour (\texttt{02\_Pour\_One}) at $t=816$ (shortly after planning step $800$, \texttt{obs~810}, where the planner commands \texttt{Tilt the bottle over the frypan}). By planning step $1200$ (cutoff \texttt{obs~1211}), however, earlier frames capturing the first pour have been evicted by FIFO context truncation, leaving no persistent working memory or long-term memory record of the completed pour. Because the bottle is no longer tilting in the remaining recent frames, the planner logs \texttt{Unknown} (\texttt{no visible pouring change, so the number of completed pours cannot be determined from this history}). This uncertainty persists through step $2100$ (\texttt{obs~2110}), where the planner resets its active goal to \texttt{None} and reports: \texttt{Unknown: whether the first or second pour has already been completed; the displayed images do not show a pour or its result}.
    \item \textit{Subsequent Execution \& Outcome:} Without historical confirmation of the first pour, the planner repeatedly re-approaches the frypan and bottle without executing a valid second pouring sequence, terminating at $66.7\%$ stage completion (\texttt{01\_Lift=Y}, \texttt{02\_Pour\_One=Y}, \texttt{03\_Pour\_Two=N}).
\end{itemize}

\noindent\textbf{Case D.1-B: Cross-Stage Goal Oscillation (\texttt{Task~22}, \texttt{Full Context}).}
\begin{itemize}
    \item \textit{Task Goal \& Historical Dependency:} \texttt{Task~22} enforces a strict cross-stage ordering constraint: first pour tomato sauce over the cookies twice, and only then open the microwave and place the cookies inside. The planner must maintain stage completion status across hundreds of control steps to prevent premature transitions.
    \item \textit{Observed Context \& Decision Trace:} In this rollout (\cref{fig:supp_d1_history_loss}b), the environment registers only the initial bottle lift (\texttt{01\_Lift\_Tomato\_Sauce} at $t=180$), with neither sauce pour completed. Because earlier trajectory history is dropped by FIFO truncation without a persistent stage record, the planner loses track of the prerequisite pouring phase and jumps ahead to downstream subgoals: at step $600$ (\texttt{obs~610}) it adopts \texttt{Current goal: Grasp the cookie box}, and at step $900$ (\texttt{obs~910}) it advances to \texttt{Open the microwave} (\texttt{Move the gripper toward the microwave handle}). At step $1200$ (\texttt{obs~1210}) and step $2400$ (\texttt{obs~2410}), observing the tomato sauce bottle resting upright near the microwave with no historical record (\texttt{Unknown: whether sauce has been poured over cookies} / \texttt{prior pour progress cannot be verified}), the planner abandons the microwave stage and regresses to \texttt{Grasp the tomato sauce bottle}.
    \item \textit{Subsequent Execution \& Outcome:} This back-and-forth oscillation between downstream microwave/cookie subgoals and upstream bottle re-grasping prevents the agent from completing either pour, ending at $33.3\%$ stage completion (\texttt{01\_Lift=Y}, \texttt{02\_Pour\_One=N}, \texttt{03\_Pour\_Two=N}).
\end{itemize}

% -------------------------------------------------------------------------
% D.2 Baseline Failure: Granularity Mismatch
% -------------------------------------------------------------------------
\subsection{Baseline Failure: Granularity Mismatch}
\label{sec:supp_d2_granularity}

\begin{figure*}[p]
  \centering
  \footnotesize
  \textbf{(a) Case D.2-A: Task 12 (\texttt{Direct Search-Tool}, step 1500): Retrieves Early Opening Phase Instead of Closing Transition}\\[2pt]
  \includegraphics[width=0.79\textwidth]{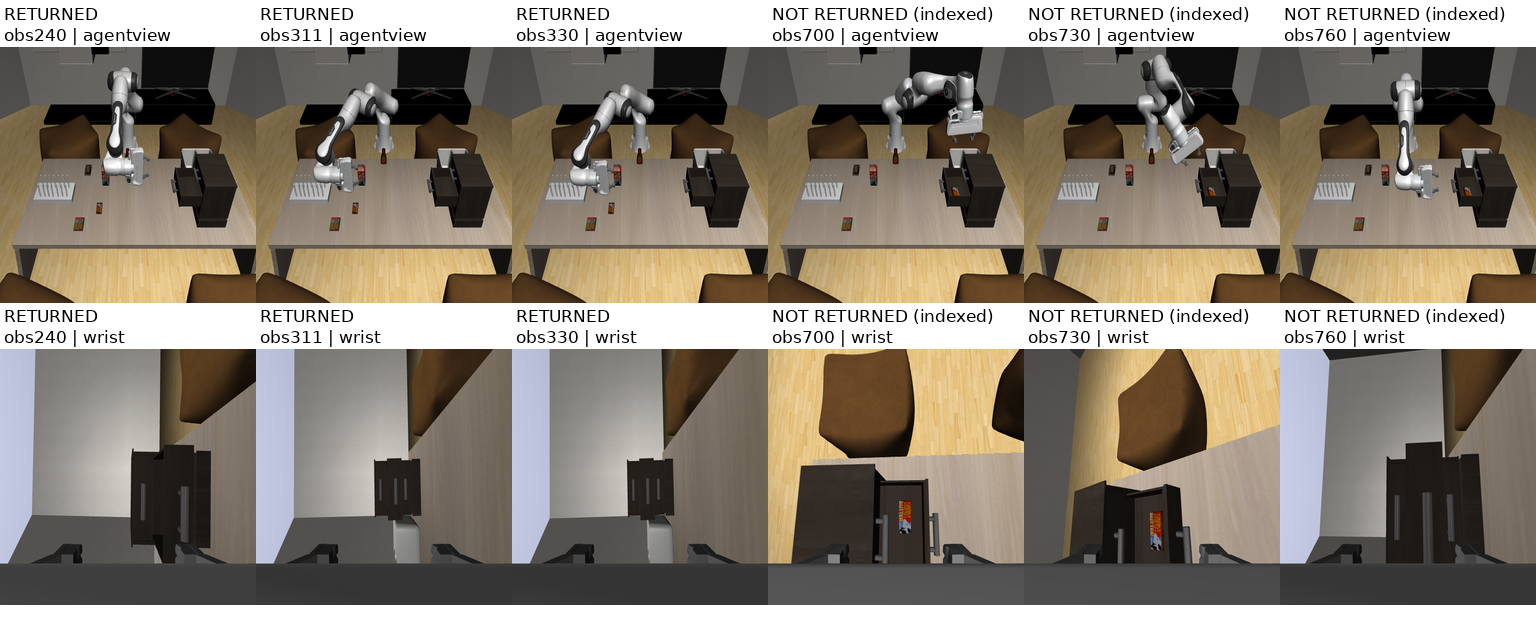}

  \vspace{5pt}
  \textbf{(b) Case D.2-B: Task 15 (\texttt{Direct Search-Tool}, step 1150): Retrieves Pre-Lift Static Frames While Omitting Milk Lift}\\[2pt]
  \includegraphics[width=0.79\textwidth]{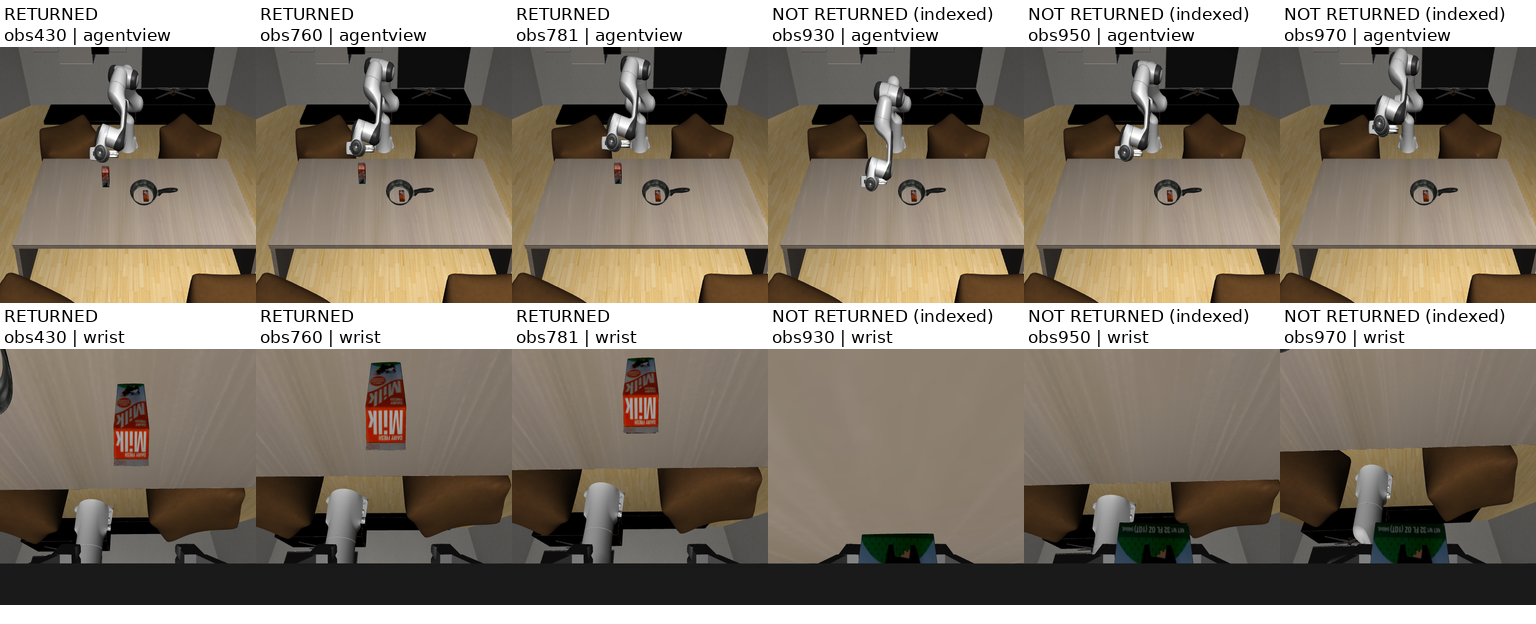}

  \vspace{5pt}
  \textbf{(c) Case D.2-C: Task 7 (\texttt{Direct Search-Tool}, step 2000): Disjoint Static Keyframes Leave Pour Count Unresolved}\\[2pt]
  \includegraphics[width=0.79\textwidth]{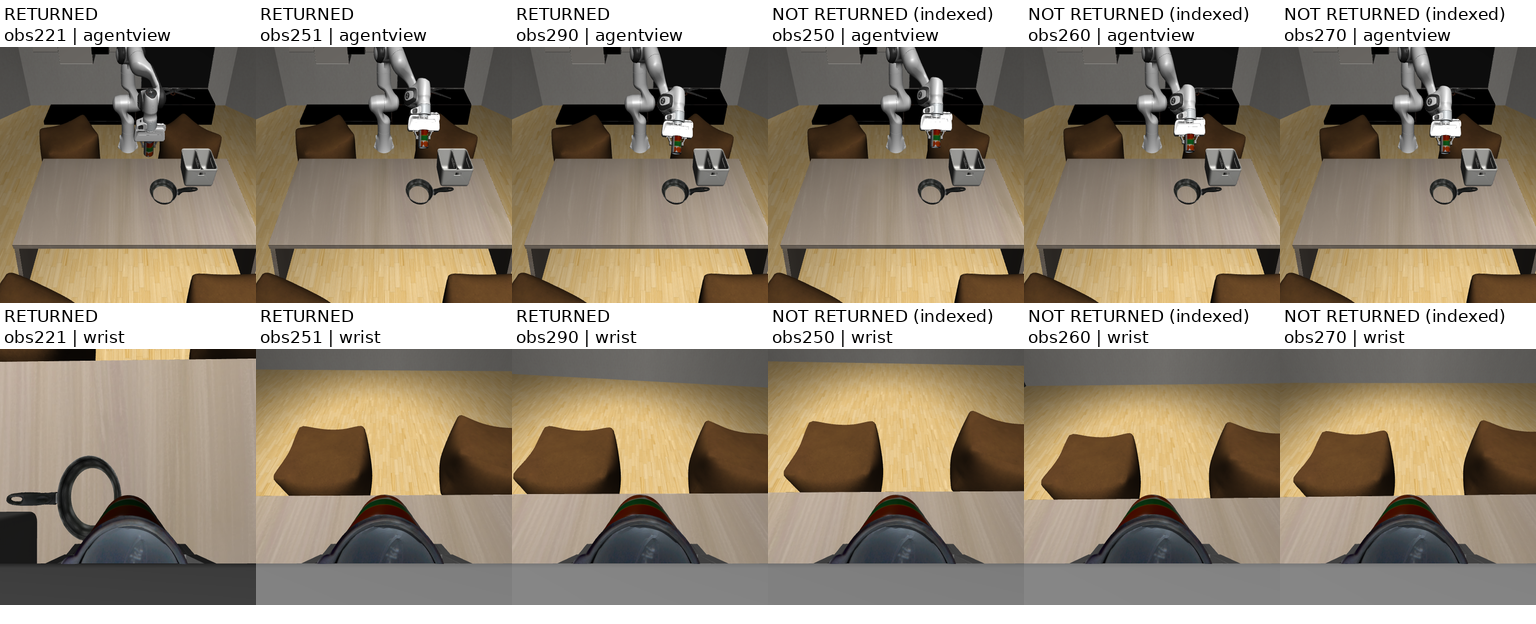}
  \caption{\textbf{Same-snapshot retrieval audit for Direct Search-Tool Retrieval (\cref{sec:supp_d2_granularity}).} In each panel, the top row shows \texttt{agentview} and the bottom row shows \texttt{wrist} camera frames from the exact same episode and causal index snapshot. The \textbf{left three columns (\texttt{RETURNED})} show keyframes actually returned to the VLM Planner by \texttt{Search\_Memory}; the \textbf{right three columns (\texttt{NOT RETURNED (indexed)})} show valid, non-excluded candidate frames that were already present in the frozen index at that step but missed by flat keyframe ranking. \textbf{(a)} In \texttt{Task~12}, querying whether the middle drawer is closed returns early opening frames (\texttt{obs~240--330}) while missing the closing transition (\texttt{obs~700--760}). \textbf{(b)} In \texttt{Task~15}, querying milk pickup history returns pre-lift tabletop frames (\texttt{obs~430--781}) while omitting the actual lift (\texttt{obs~930--970}). \textbf{(c)} In \texttt{Task~7}, discrete keyframes (\texttt{obs~221--300} and \texttt{1111--1151}) leave an 810-step gap and cannot establish whether two pours completed in sequence.}
  \label{fig:supp_d2_granularity}
\end{figure*}

Equipping the VLM Planner with flat keyframe search (\textbf{Direct Search-Tool Retrieval}) provides access to long-term visual history, but matching free-form text queries against an unsegmented pool of static keyframes exposes a fundamental \textit{granularity and temporal alignment mismatch}. By auditing the actual \texttt{Search\_Memory} queries, the returned keyframe sets, and the complete frozen index snapshots from the same planning turns (\cref{fig:supp_d2_granularity}), we identify two recurring failure mechanisms: (i)~\textit{cross-phase temporal misretrieval}, where static visual similarity retrieves frames from the wrong manipulation stage while missing valid state-transition frames that were already present in the index (\textbf{Cases~D.2-A} and \textbf{D.2-B}), and (ii)~\textit{sparse temporal coverage}, where isolated keyframes separated by hundreds of steps cannot verify continuous multi-step dynamics (\textbf{Case~D.2-C}).

\noindent\textbf{Case D.2-A: Cross-Phase Misretrieval of Drawer Closing (\texttt{Task~12}, \texttt{Direct Search-Tool}).}
\begin{itemize}
    \item \textit{Task Goal \& Historical Dependency:} \texttt{Task~12} requires opening the middle drawer, placing cookies and chocolate inside, and closing the drawer. At later steps, the planner must verify the drawer's open-to-closed state transition and gripper separation.
    \item \textit{Observed Context \& Retrieval Trace:} At step $750$, the planner observes the drawer closing across \texttt{obs~709--759}. At step $1500$ (cutoff \texttt{obs~1511}, $590$ indexed candidates), to verify whether the drawer is fully closed and clear of the gripper, the planner issues: \texttt{Search\_Memory(\{"query": "earlier views showing the gripper's contact with the middle drawer and whether the drawer is closed or still moving"\})}. Flat embedding search returns \texttt{OK} with $8$ timepoints ($16$ dual-camera images: \texttt{obs~240, 241, 250, 251, 261, 290, 311, 330}), all belonging to the initial drawer-opening phase (\cref{fig:supp_d2_granularity}a, left). A second query for \texttt{"later views after the middle drawer was closed..."} returns \texttt{NO\_MATCH}. Inspection of the frozen index snapshot (\texttt{816fea45...}) confirms that frames capturing the actual closing transition (\texttt{obs~700, 730, 760}, \cref{fig:supp_d2_granularity}a, right) were already indexed and legal under the causal cutoff, yet flat visual-text matching ranked the visually similar early opening frames higher.
    \item \textit{Subsequent Execution \& Outcome:} Failing to recover the closing transition from memory, the planner continues issuing gripper-retraction and re-opening commands without completing object placement ($33.3\%$ stage score).
\end{itemize}

\noindent\textbf{Case D.2-B: Omission of Completed Pickup Event (\texttt{Task~15}, \texttt{Direct Search-Tool}).}
\begin{itemize}
    \item \textit{Task Goal \& Historical Dependency:} \texttt{Task~15} requires placing butter into the frypan, lifting the milk carton to pour twice over the pan, and placing the carton down. After an initial lift attempt, the planner must verify whether the milk carton was already picked up or tilted.
    \item \textit{Observed Context \& Retrieval Trace:} The environment registers \texttt{01\_Lift\_Milk} at $t=938$, with the carton clearly elevated across \texttt{obs~930--970}. At step $1150$ (cutoff \texttt{obs~1161}, $450$ indexed candidates), the planner queries: \texttt{Search\_Memory(\{"query": "Earlier views showing whether the milk carton was picked up, tilted over the frypan/butter, or returned to the table; evidence of completed milk pours"\})}. Flat retrieval returns $8$ timepoints (\texttt{obs~430, 431, 760, 761, 770, 771, 780, 781}) that all precede the lift (\cref{fig:supp_d2_granularity}b, left), while two follow-up pouring queries return \texttt{NO\_MATCH}. Again, our same-snapshot audit (\texttt{34638779...}) shows that the true lift frames (\texttt{obs~930, 950, 970}, \cref{fig:supp_d2_granularity}b, right) were present in the index and not excluded by the recent buffer, but were missed by flat top-$k$ ranking.
    \item \textit{Subsequent Execution \& Outcome:} The planner terminates search with \texttt{control=insufficient}, concludes that pickup remains unestablished, and reverts to re-grasping the carton at its earlier tabletop position ($33.3\%$ stage score).
\end{itemize}

\noindent\textbf{Case D.2-C: Disjoint Keyframes Fail to Verify Sequential Pours (\texttt{Task~7}, \texttt{Direct Search-Tool}).}
\begin{itemize}
    \item \textit{Task Goal \& Historical Dependency:} On the shared \texttt{Task~7}, the environment registers bottle lift at $t=164$ and the first pour (\texttt{02\_Pour\_One}) at $t=252$. At step $2000$ (cutoff \texttt{obs~2011}, $794$ indexed candidates), the planner must determine whether one or two pours have occurred.
    \item \textit{Observed Context \& Retrieval Trace:} The planner issues five consecutive \texttt{Search\_Memory} queries for the held/tilted bottle and pouring sequence. The first query (\texttt{"Earlier views showing the tomato sauce bottle held over or tilted above the frypan, and whether a first or second pour occurred"}) returns $8$ discrete timepoints (\texttt{obs~221, 251, 290, 300, 1111, 1131, 1150, 1151}; \cref{fig:supp_d2_granularity}c, left), while all four follow-up queries for pouring motion and pan contents return \texttt{NO\_MATCH}. Although \texttt{obs~251} lies near the first pour, the returned set jumps across an $810$-observation gap from \texttt{obs~300} to \texttt{obs~1111} (where the bottle is already near the drainer) and omits adjacent pouring-motion frames such as \texttt{obs~250, 260, 270} (\cref{fig:supp_d2_granularity}c, right).
    \item \textit{Subsequent Execution \& Outcome:} Because isolated static keyframes cannot establish continuous pouring dynamics or count two distinct tipping motions, the planner outputs \texttt{control=insufficient} (\texttt{no completed first pour is established in working memory}) and remains stuck attempting the first pour ($66.7\%$ stage score).
\end{itemize}

% -------------------------------------------------------------------------
% D.3 DrillMem Success
% -------------------------------------------------------------------------
\subsection{DrillMem Success}
\label{sec:supp_d3_success}

\begin{figure*}[p]
  \centering
  \footnotesize
  \textbf{(a) Case D.3-A: Task 8 (\texttt{DrillMem}): Working Memory Retains Cross-Stage Fact; Need Gate Halts (100\%)}\\[3pt]
  \begin{minipage}[t]{0.24\textwidth}
    \centering
    \suppframe{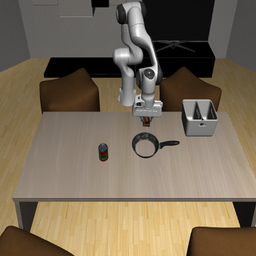}\\[2pt]
    {\scriptsize \textbf{Step 350 (\texttt{obs 360}, current)}\\Carries chocolate above frypan and opens gripper to release.}
  \end{minipage}\hfill
  \begin{minipage}[t]{0.24\textwidth}
    \centering
    \suppframe{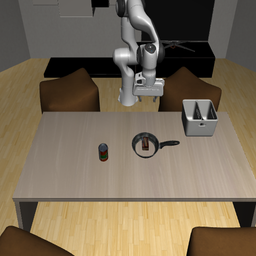}\\[2pt]
    {\scriptsize \textbf{Step 400 (\texttt{obs 410}, current)}\\Chocolate confirmed in pan; fact committed to $\mathcal{M}_t^{\text{work}}$, switches to sauce.}
  \end{minipage}\hfill
  \begin{minipage}[t]{0.24\textwidth}
    \centering
    \suppframe{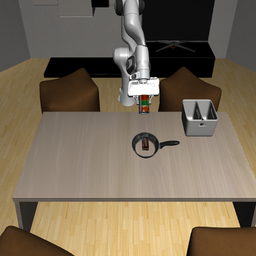}\\[2pt]
    {\scriptsize \textbf{Step 650 (\texttt{obs 660}, current)}\\\texttt{obs 410} fact retained in $\mathcal{M}_t^{\text{work}}$; \texttt{need\_gate} selects \texttt{no\_history} (0 LTM imgs).}
  \end{minipage}\hfill
  \begin{minipage}[t]{0.24\textwidth}
    \centering
    \suppframe{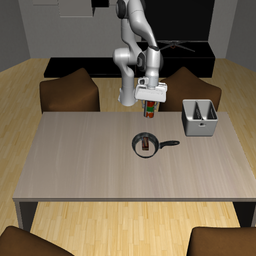}\\[2pt]
    {\scriptsize \textbf{Step 750 (\texttt{obs 760}, current)}\\Moves bottle over frypan and completes both sauce pours (100\%).}
  \end{minipage}

  \vspace{8pt}
  \textbf{(b) Case D.3-B: Task 10 (\texttt{DrillMem}): L1$\to$L2 Keyframe Grounding Disambiguates Bottle Grasp (100\%)}\\[3pt]
  \begin{minipage}[t]{0.24\textwidth}
    \centering
    \suppframe{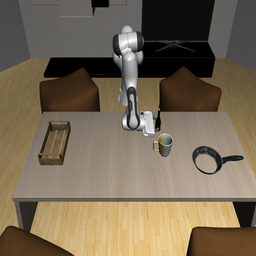}\\[2pt]
    {\scriptsize \textbf{Step 750 (L2 retrieved \texttt{obs 139})}\\L1 outcome \texttt{unknown}; drills to L2 showing earlier open-gripper approach.}
  \end{minipage}\hfill
  \begin{minipage}[t]{0.24\textwidth}
    \centering
    \suppframe{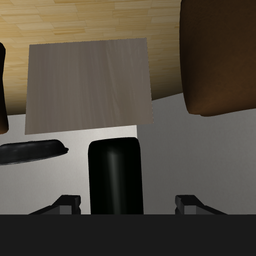}\\[2pt]
    {\scriptsize \textbf{Step 750 (L2 retrieved \texttt{obs 279}, wrist)}\\L2 wrist keyframe shows prior stationary open gripper around bottle neck.}
  \end{minipage}\hfill
  \begin{minipage}[t]{0.24\textwidth}
    \centering
    \suppframe{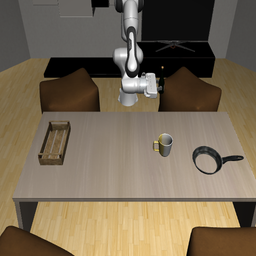}\\[2pt]
    {\scriptsize \textbf{Step 750 (\texttt{obs 760}, current)}\\Contrasted with L2 history, closed fingers (\texttt{\textasciitilde 0.02}) confirm body grasp $\to$ lift.}
  \end{minipage}\hfill
  \begin{minipage}[t]{0.24\textwidth}
    \centering
    \suppframe{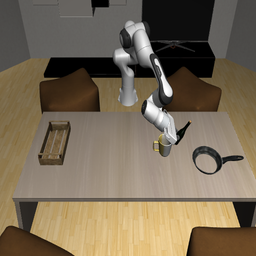}\\[2pt]
    {\scriptsize \textbf{Step 1150 (\texttt{obs 1160}, current)}\\Carries lifted wine bottle above mug and completes both pours (100\%).}
  \end{minipage}

  \vspace{8pt}
  \textbf{(c) Case D.3-C: Task 7 (\texttt{DrillMem}): Progressive L1$\to$L2$\to$L3 Temporal Slice Verification Confirms Two Pours and Drainer Transfer (100\%)}\\[3pt]
  \begin{minipage}[t]{0.24\textwidth}
    \centering
    \suppframe{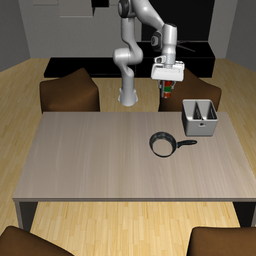}\\[2pt]
    {\scriptsize \textbf{Retrieved L3 Slice (\texttt{obs 807}, agentview)}\\L1/L2 insufficient for pour count; $\pi_{\text{drill}}$ opens L3 temporal slice \texttt{[807, 840]}.}
  \end{minipage}\hfill
  \begin{minipage}[t]{0.24\textwidth}
    \centering
    \suppframe{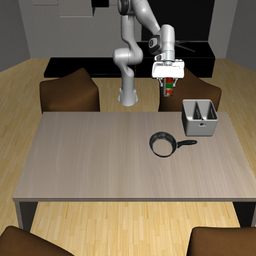}\\[2pt]
    {\scriptsize \textbf{Retrieved L3 Slice (\texttt{obs 813}, agentview)}\\Dense L3 sampling (\texttt{obs 807--817}) verifies first pour tilting over pan.}
  \end{minipage}\hfill
  \begin{minipage}[t]{0.24\textwidth}
    \centering
    \suppframe{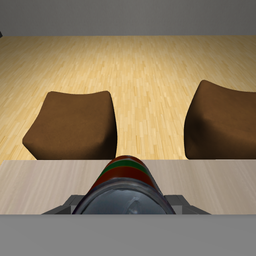}\\[2pt]
    {\scriptsize \textbf{Retrieved L3 Slice (\texttt{obs 1215}, wrist)}\\Dense L3 sampling (\texttt{obs 1210--1220}) verifies second pour.}
  \end{minipage}\hfill
  \begin{minipage}[t]{0.24\textwidth}
    \centering
    \suppframe{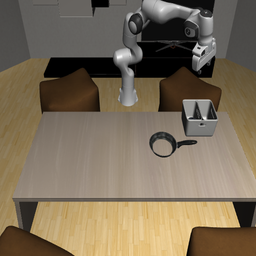}\\[2pt]
    {\scriptsize \textbf{Subsequent Execution (\texttt{obs 1460})}\\With both pours verified, planner advances to transfer bottle into drainer (100\%).}
  \end{minipage}
  \caption{\textbf{Qualitative trajectories of DrillMem progressive memory retrieval (\cref{sec:supp_d3_success}).} Actual model input and retrieved L2/L3 frames exported from episode archives. \textbf{(a)} In \texttt{Task~8}, Working Memory $\mathcal{M}_t^{\text{work}}$ preserves the verified chocolate-placement fact (\texttt{obs~410}) after it leaves the recent visual window, allowing $\pi_{\text{drill}}$'s \texttt{need\_gate} to skip external retrieval with zero historical images. \textbf{(b)} In \texttt{Task~10}, $\pi_{\text{drill}}$ drills from L1 to L2 keyframes (\texttt{obs~97--420}) to contrast earlier open-gripper attempts against the current closed grasp (\texttt{obs~760}). \textbf{(c)} In \texttt{Task~7}, $\pi_{\text{drill}}$ drills down to L3 temporal video slices across both pouring intervals (\texttt{obs~807--817} and \texttt{obs~1210--1220}) to verify the two-pour sequence and advance the planner to bowl-drainer placement.}
  \label{fig:supp_d3_success}
\end{figure*}

DrillMem resolves both failure modes above by combining persistent symbolic state tracking in Working Memory ($\mathcal{M}_t^{\text{work}}$) with event-segmented hierarchical storage ($\mathcal{M}_t^{\text{bank}}$) and coarse-to-fine retrieval via the lightweight Memory Driller ($\pi_{\text{drill}}$). Rather than forcing every historical query through a single static representation, $\pi_{\text{drill}}$ adapts retrieval depth to the exact epistemic demand of the current subgoal (\cref{fig:supp_d3_success}):
(i)~halting at the \texttt{need\_gate} when $\mathcal{M}_t^{\text{work}}$ already preserves a verified cross-stage fact (\textbf{Case~D.3-A}),
(ii)~drilling from L1 summaries to L2 keyframes when static posture disambiguation is needed (\textbf{Case~D.3-B}), and
(iii)~drilling to L3 continuous temporal video slices when sequential motion dynamics and action counts must be verified (\textbf{Case~D.3-C}).

\noindent\textbf{Case D.3-A: Working Memory Retention and Need-Gate Early Stopping (\texttt{Task~8}, \texttt{DrillMem}).}
\begin{itemize}
    \item \textit{Task Goal \& Historical Dependency:} \texttt{Task~8} requires placing chocolate into the frypan first, then picking up the tomato sauce bottle and pouring over the chocolate twice. Once the planner switches to manipulating the sauce bottle, it must remember that the prerequisite chocolate placement is already complete even when the chocolate is occluded or earlier placement frames have exited $\mathcal{M}_t^{\text{rec}}$.
    \item \textit{Observed Context \& Retrieval/Decision Trace:} At step $350$--$400$ (cutoff \texttt{obs~411}; \cref{fig:supp_d3_success}a), the planner observes the chocolate block released into the frypan basin at \texttt{obs~410}, commits the grounded fact (\texttt{Chocolate is in the frypan ... at obs 410}) into Working Memory $\mathcal{M}_t^{\text{work}}$, and switches the active subgoal to \texttt{Pick up tomato sauce}. By step $650$ (cutoff \texttt{obs~661}), the recent visual window spans \texttt{obs~140} and \texttt{obs~510--660}, no longer containing \texttt{obs~410}. However, because $\mathcal{M}_t^{\text{work}}$ retains the cited \texttt{obs~410} placement fact and current observation \texttt{obs~660} shows the sauce bottle lifted off the table, $\pi_{\text{drill}}$'s entry \texttt{need\_gate} selects \texttt{no\_history} (\texttt{status=no\_ltm\_needed}: \texttt{OmniJev judged current working memory sufficient before retrieval}).
    \item \textit{Subsequent Execution \& Outcome:} Avoiding unnecessary long-term retrieval ($0$ historical images loaded), the planner immediately issues \texttt{Move the tomato sauce bottle above the frypan} at step $650$, tilts the bottle at step $750$ (\texttt{obs~760}), and completes all task stages ($100.0\%$ stage completion, \texttt{01\_Lift=Y}, \texttt{02\_Pour\_One=Y}, \texttt{03\_Pour\_Two=Y}).
\end{itemize}

\noindent\textbf{Case D.3-B: Progressive L1$\to$L2 Keyframe Grounding (\texttt{Task~10}, \texttt{DrillMem}).}
\begin{itemize}
    \item \textit{Task Goal \& Historical Dependency:} \texttt{Task~10} requires picking up the wine bottle, pouring wine into the mug twice, and placing the bottle back on the table. When repeated grasp attempts occur near the bottle neck, the planner must distinguish earlier stationary open-gripper failures from a secure closed grasp on the bottle body before initiating a vertical lift.
    \item \textit{Observed Context \& Retrieval/Decision Trace:} At step $700$ (\texttt{obs~710}), the gripper remains open around the bottle neck and the planner commands \texttt{Lower the gripper along the bottle}. At step $750$ (cutoff \texttt{obs~761}; \cref{fig:supp_d3_success}b), $\pi_{\text{drill}}$ triggers retrieval (\texttt{need\_gate=need\_history}) and locates the bottle-approach event via \texttt{search\_l1} and \texttt{open\_l1} (\texttt{event b770de66...}, \texttt{rev~5}). Because the L1 summary (\texttt{Summary: The robot arm continues to remain stationary with its open gripper positioned around the wine bottle; observed outcome: unknown}) does not visually resolve the finger-contact geometry (\texttt{l1\_sufficiency=insufficient}), $\pi_{\text{drill}}$ drills down via \texttt{open\_l2} across three keyframe pages, assembling an Evidence Packet with $8$ L2 keyframes (\texttt{obs~97, 139, 140, 218, 279, 280, 419, 420}, including wrist view \texttt{obs~279}; terminating at the $8$-timepoint visual budget cap).
    \item \textit{Subsequent Execution \& Outcome:} Contrasting the retrieved L2 open-gripper keyframes against recent observation \texttt{obs~760} (where the gripper has lowered onto the bottle body with finger joints closed from $\sim 0.04$ to $\sim 0.02$), the planner verifies the grasp and transitions to \texttt{Lift the wine bottle} (step $750$), executes a vertical lift (step $800$--$850$, \texttt{obs~860}), translates the bottle above the mug (step $1150$, \texttt{obs~1160}), and completes both pours ($100.0\%$ stage completion, \texttt{01\_Lift=Y}, \texttt{02\_Pour\_One=Y}, \texttt{03\_Pour\_Two=Y}).
\end{itemize}

\noindent\textbf{Case D.3-C: Progressive L1$\to$L2$\to$L3 Temporal Slice Verification (\texttt{Task~7}, \texttt{DrillMem}).}
\begin{itemize}
    \item \textit{Task Goal \& Historical Dependency:} Corresponding to \cref{sec:exp_qualitative} and \cref{fig:case_study}b, \texttt{Task~7} requires verifying that both consecutive tomato-sauce pours over the frypan have been completed in sequence before transferring the bottle into the bowl drainer. Unlike static placement facts (\textbf{Case~D.3-A}) or single-grasp postures (\textbf{Case~D.3-B}), counting two consecutive pours is an inherently temporal property that cannot be established from current bottle appearance or isolated keyframes (\textbf{Cases~D.1-A} and \textbf{D.2-C}).
    \item \textit{Observed Context \& Retrieval/Decision Trace:} To verify whether two distinct pours have already occurred (\cref{fig:supp_d3_success}c), $\pi_{\text{drill}}$ first inspects the earlier archived pouring event (spanning \texttt{obs~[807, 840]}), opening its L1 summary (\texttt{Summary: The robot tilts the tomato sauce bottle above the frypan to prepare for pouring; observed outcome: unknown}) and L2 keyframes (\texttt{obs~807, 839}). Because static boundary views only show the bottle held above the pan without proving completed tipping motion, $\pi_{\text{drill}}$ marks both coarse levels insufficient (\texttt{l1\_sufficiency=insufficient}, \texttt{l2\_sufficiency=insufficient}) and drills down to L3 via \texttt{l3\_slices} and \texttt{open\_l3\_slice}, where dense L3 sampling over \texttt{obs~807--817} (\eg, \texttt{obs~807, 813}) confirms the first pour. Because a single pouring event establishes only one pour, $\pi_{\text{drill}}$ expands retrieval to the subsequent pouring candidate (\texttt{add\_event} within the $K_{\text{max}}=3$ event budget) and drills to its L3 slice with dense sampling over \texttt{obs~1210--1220} (\eg, synchronized wrist view \texttt{obs~1215}), verifying completion of the second pour in temporal order.
    \item \textit{Subsequent Execution \& Outcome:} With the two-pour historical dependency resolved by L3 temporal evidence and recent observations confirming the bottle held ready for transfer, the VLM Planner advances from the pouring phase to transferring and releasing the tomato sauce bottle into the bowl drainer (\cref{fig:supp_d3_success}c, \texttt{obs~1460}), achieving full task completion ($100.0\%$). Together with \textbf{Cases~D.1-A} and \textbf{D.2-C} on the same task, this comparison demonstrates why event-aligned L1$\to$L3 progressive retrieval is essential when high-level decisions depend on fine-grained temporal action histories.
\end{itemize}

\FloatBarrier

\end{document}